\documentclass[letterpaper]{article} \usepackage{aaai2027}  \usepackage[hyphens]{url}  \usepackage{graphicx}    \usepackage{natbib}  \usepackage{caption} \usepackage{multirow} 
\usepackage{algorithm}
\usepackage{algorithmic}

\usepackage{newfloat}
\usepackage{listings}
\DeclareCaptionStyle{ruled}{labelfont=normalfont,labelsep=colon,strut=off} \floatstyle{ruled}
\newfloat{listing}{tb}{lst}{}
\floatname{listing}{Listing}

\usepackage{booktabs}
\usepackage{colortbl}
\usepackage{placeins}
\definecolor{OverLoCKRow}{RGB}{232,242,255}

\def\modelname{LOL}
\newcommand{\modelfullname}{\textbf{L}ight-\textbf{O}ver\textbf{L}oCK}

\title{\modelname{}: A Lightweight Vision Backbone with Overview-Guided Context Integration}
\author{Muquan Yu\equalcontrib, Meng Lou\equalcontrib, Yizhou Yu}
\affiliations{School of Computing and Data Science, The University of Hong Kong\\
\texttt{muquan.yu@connect.hku.hk}, \texttt{loumeng@connect.hku.hk}, \texttt{yizhouy@acm.org}}

\copyrighttext{\raggedright Accepted at the Forty-First AAAI Conference on Artificial Intelligence (AAAI 2027).}

\begin{document}

\maketitle

\begin{abstract}
Under limited computational budgets such as constraints on latency and trainable parameters, it remains challenging to embed sufficient representation capacity into lightweight vision backbones, making it difficult to simultaneously preserve object-level context and fine spatial details throughout the network.
Existing methods primarily focus on improving feature representations through micro-level module designs, while leveraging architecture-level improvements in lightweight models remains largely unexplored.
In this work, we introduce LOL, a two-stage vision backbone that first captures a coarse overview perception as contextual guidance, which is subsequently used to drive finer-grained semantic refinement. This design effectively boosts representation capacity while adhering to strict computational constraints.
Our method features a novel Overview-Focus Joint Attention (OFJA) module that establishes bidirectional interactions between overview features and spatially detailed features over a subset of channels. Additionally, a Memory-Key Attention (MKA) mechanism strengthens overview formation using learnable, image-independent memory priors.
LOL achieves strong accuracy--efficiency trade-offs across a broad range of vision tasks.
For example, \modelname-T attains 79.2\% top-1 accuracy on ImageNet-1K, outperforming CARE-S0 by 0.8\% with 12\% lower latency. On COCO, it exceeds LSNet-B by 0.5\% in $\mathrm{AP}^{\mathrm{b}}$ while using 29\% fewer GFLOPs and roughly one-third of the parameters. On ADE20K, it improves upon FAT-B0 by 0.4\% in mIoU with 37\% lower latency.

\end{abstract}

\begin{links}
\link{Code}{https://github.com/leomqyu/Light-OverLoCK}
\end{links}

\section{Introduction}

Lightweight vision backbones make visual recognition practical under tight computational budgets, where accuracy is balanced against latency and computational cost~\citep{ma2018shufflenetv2practicalguidelines,sandler2019mobilenetv2invertedresidualslinear,zhang2023emo}.
Their efficiency is typically achieved through compact architectures with fewer parameters, narrower feature dimensions, shallower stages, and inexpensive operators such as depthwise convolution and compact attention \citep{li2022efficientformer,vasu2023fastvit,vasu2023mobileone,wang2024repvit}.
However, these efficiency-driven choices also limit how effectively visual evidence can be integrated across spatial locations and network stages. As a result, local cues may remain semantically ambiguous, and fine spatial details can be weakened before they are associated with broader context~\citep{yu2018bisenetbilateralsegmentationnetwork,wang2020deephighresolutionrepresentationlearning,guo2022van}.
Preserving rich representations without introducing substantial computational overhead is therefore a central challenge in lightweight model design.

\begin{figure}[t]
\centering
\includegraphics[width=0.95\columnwidth]{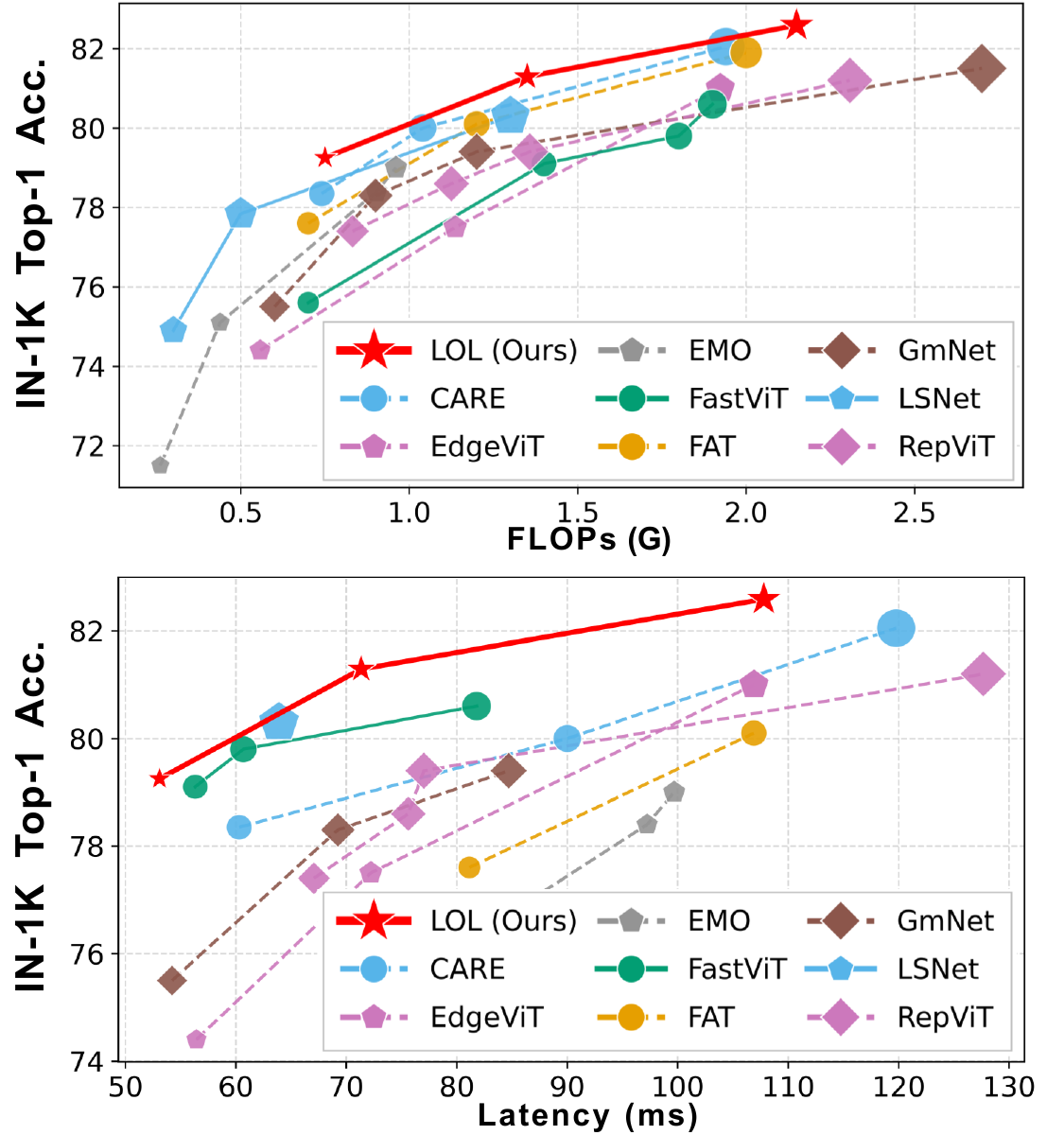}
\caption{ImageNet-1K classification performance comparison between our \modelname{} models and other backbones. The size of data points is proportional to parameter count.}
\label{fig:line_plot}
\end{figure}

\begin{figure}[!t]
\centering
\includegraphics[width=0.95\columnwidth]{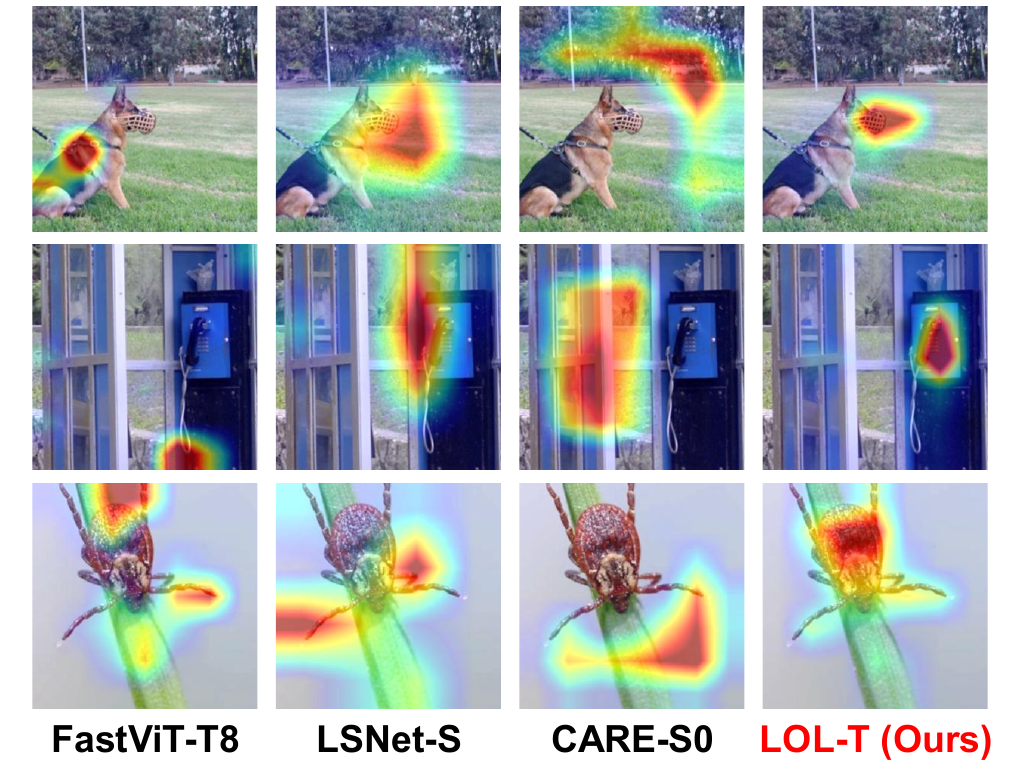}
\caption{Class activation maps produced by Grad-CAM~\cite{selvaraju2020grad} for \emph{muzzle}, \emph{pay-phone}, and \emph{tick} (from top to bottom). Under limited representational bandwidth, lightweight backbones can be distracted by surrounding textures and irrelevant objects, yielding misplaced responses. Overview-guided refinement helps \modelname{} maintain attention on the intended object and recover broader, more continuous activation while preserving fine structures.}
\label{fig:gradcam}
\end{figure}

Existing lightweight backbones largely improve the representation--efficiency trade-off by strengthening contextual aggregation and feature interaction through module-level designs. More expressive spatial operators enlarge the range of spatial aggregation, efficient attention mechanisms enable broader feature interactions at manageable cost, and global--local mixers combine fine-grained details with wider contextual information \citep{han2020ghostnetfeaturescheapoperations,wang2022pvtv2,zhang2023emo,liu2023efficientvitmemoryefficientvision,Lou_2025_transxnet,li2023efficientformerv2,zhou2025care,xu2026hgpe}. 
However, while these module-level advances effectively improve representation learning and interaction, a complementary challenge lies in how semantic representations are organized and propagated across the compact network. Limited depth and width restrict the representational bandwidth available during stage-wise propagation, such that context captured by efficient modules may still be diluted or entangled with salient local textures, background patterns, and other competing visual cues~\cite{chen2020globalcontextawareprogressiveaggregation,nguyen2021widedeepnetworkslearn}. Figure~\ref{fig:gradcam} illustrates this limitation: state-of-the-art lightweight backbones still tend to mislocalize the target or respond strongly to surrounding textures and objects, causing their activations to drift away from relevant regions and lose semantic focus.

Recent work introduced the Overview-First-Look-Closely-Next (OverLoCK) principle for computational visual perception ~\cite{lou2025overlock}. Drawing on the coarse-to-fine process of human perception~\citep{navon1977globalprecedence,oliva2006gist}, it demonstrates that computational visual processing can similarly benefit from first establishing an overview and then refining finer details with reference to it.
Motivated by this observation, we explore an architecture-level reorganization of lightweight vision backbones, in which visual evidence is consolidated into a compact overview and retained as the overview context for subsequent feature refinement. Instead of relying on lightweight feature representations to preserve and recover all relevant context across bandwidth-limited network stages, the compact overview keeps this context available throughout fine-grained processing. 

Following this idea, we propose \modelfullname{} (\modelname{}), a family of lightweight vision backbones that preserves representation capacity through overview-guided context integration. \modelname{} first extracts a hierarchy of visual evidence and then condenses it into a compact overview that captures the coarse contextual organization of the input. This overview is made available throughout the remaining stages to guide the refinement of spatially detailed features, allowing local cues to be interpreted with reference to the overview context. Such guidance helps preserve coherent overview context while detailed structures are progressively refined, rather than requiring the limited lightweight feature space alone to carry and reconstruct all relevant context through successive transformations. By providing a dedicated pathway that constructs and maintains an overview context to guide detailed features, \modelname{} preserves richer representations under tight computational budgets.

To realize overview-guided refinement within the strict efficiency constraints of lightweight backbones, we further introduce two efficient operators: Overview-Focus Joint Attention (OFJA) and Memory-Key Attention (MKA). OFJA establishes bidirectional interaction between the overview and spatially detailed features, allowing the overview to guide refinement while continuing to incorporate newly processed contextual evidence. The OFJA interaction is applied only to a subset of feature channels, while the remaining channels are preserved for efficient local convolutions. 
Memory-Key Attention (MKA) strengthens overview context generation by leveraging learnable and image-independent memory representations. By storing static memory priors, MKA reduces the image-dependent computation required to construct the overview context while injecting expressive representations beyond those available from narrow image features alone.
Together, OFJA and MKA make persistent overview guidance efficient and practical for lightweight backbones.

\modelname{} consistently achieves strong accuracy--efficiency trade-offs across both image recognition and dense prediction tasks. On ImageNet-1K, \modelname-T reaches 79.2\% top-1 accuracy, outperforming CARE-S0 by 0.8\% while reducing latency by 12\%, as shown in Figure~\ref{fig:line_plot}. The same advantage extends to downstream tasks: on COCO, it surpasses LSNet-B by 0.5\% box AP and 0.6\% mask AP with 29\% fewer GFLOPs and roughly one-third of the parameters, while on ADE20K it exceeds FAT-B0 by 0.4\% mIoU with 37\% lower latency. 
These consistent improvements place \modelname{} on a favorable accuracy--efficiency frontier and demonstrate that architecture-level overview guidance provides an effective means of strengthening compact visual representations for lightweight vision backbones.

\section{Related Work}

\begin{figure*}[!t]
\centering
\includegraphics[width=1\textwidth]{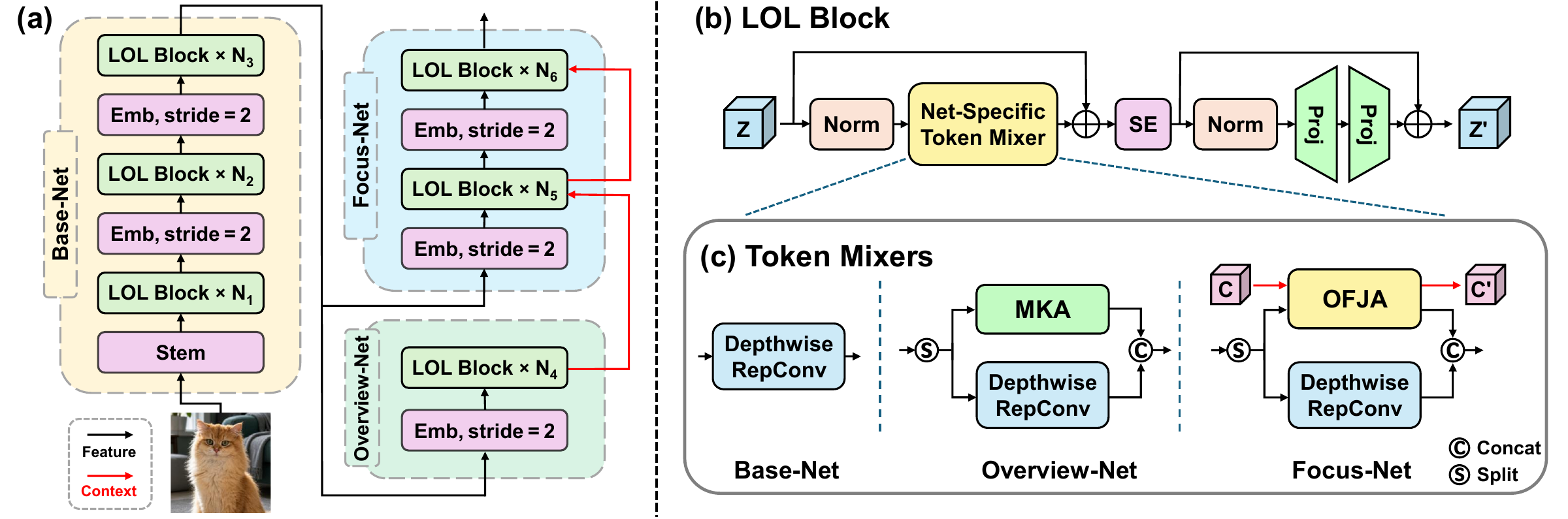}
\caption{Overall architecture and role-aware mixer allocation of \modelname{}. (a) The Base--Overview--Focus pathway. (b) The \modelname{} building blocks. (c) Role-specific token mixers for the Base-Net, Overview-Net, and Focus-Net.}
\label{fig:architecture}
\end{figure*}

\subsection{Lightweight Vision Backbones}
Lightweight vision backbones improve the accuracy--efficiency trade-off through different strategies. Deployment-oriented approaches use structural reparameterization, hardware-aware operators, efficient convolution, or sparse graph propagation to reduce practical inference cost \citep{ma2018shufflenetv2practicalguidelines,vasu2023mobileone,vasu2023fastvit,wang2024repvit,li2022efficientformer,li2023efficientformerv2,liu2022convnext,wang2025econvnext,wang2026polynext,munir2023mobilevig,avery2024mobilevigv2,wang2025gmnet,setyawan2026microvitv2}. Other approaches construct multi-scale representations through hierarchical downsampling, windowed or regional interaction, cross-scale fusion, and lightweight convolutional or MLP token mixing \citep{wang2021pvt,wang2022pvtv2,liu2021swin,zhang2021rest,wang2022crossformer,han2022pyramidtnt,yang2022focalnet,yu2021poolformer,tang2021wavemlp,guo2022van,pan2022edgevit,zhang2023emo}. More recent designs enlarge the effective context through complementary mechanisms. Factorized or linearized attention reduces the cost of token interactions, adaptive local--global fusion combines information at different spatial scales, and dedicated memory or context branches provide a separate route for contextual information \citep{fan2023fat,zhou2025care,wang2025lsnet,xu2026hgpe,meng2025nalaformer,fu2025segmanomniscalecontextmodeling,han2023flatten,han2024agent,guo2024slab}.

\subsection{Feature Interaction Pathways in Visual Perception}
Vision backbones differ in the pathways through which information is exchanged. Sequential pyramid designs combine convolution and attention within efficient blocks or successive stages: convolution captures local structure, while attention enables longer-range token interaction \citep{dai2021coatnet,vasu2023fastvit,pan2022edgevit}. Beyond this stage-wise flow, parallel and multi-branch architectures maintain distinct streams that differ in resolution or processing role. These streams exchange information through projections, bridge tokens, cross-attention, feature partitioning, memory, or large-field branches \citep{peng2021conformer,chen2022mobileformer,chen2021crossvit,zhou2025care,lou2026a2mambaattentionaugmentedstatespace,wang2025lsnet,xu2026hgpe,Lou_2025_sparx}. 
Inspired by the Overview-First-Look-Closely-Next (OverLoCK) principle of human visual perception, recent work introduces a context-to-detail feature interaction pathway that first constructs an overview then retains it as contextual guidance for subsequent feature refinement, allowing representations to be refined with reference to broader contextual information \citep{lou2025overlock}.

\subsection{Context-Augmented Attention and Learnable Attention Parameters}

Attention can be enriched with context tokens that are learned jointly with the backbone or derived adaptively from each input. Class and distillation tokens serve as readouts for image-level recognition and distillation, respectively. Other context tokens maintain a compact global representation, compress the input into a smaller latent set, or provide auxiliary storage for internal computation~\citep{dosovitskiy2021vit,touvron2021deit,chen2022mobileformer,ryoo2021tokenlearner,jaegle2021perceiver,darcet2024vitregisters,chen2025visiontransformersselfdistilledregisters,song2026visiontransformersneedalltoall,shi2026visiontransformersneedregisters}.
Another direction introduces learnable parameters directly into attention: persistent memory and prefix-tuning augment language models with learned key--value states, whereas TransNeXt incorporates learned tokens into visual attention affinities~\citep{li2021prefixtuningoptimizingcontinuousprompts,sukhbaatar2019augmentingselfattentionpersistentmemory,shi2024transnextrobustfovealvisual}. Adaptive model behavior can also be achieved through
dynamic expert routing or reward-shaped optimization
~\citep{lou2026scalingcontinuallearning300,lou2026parametersexpertsadaptingvision,
lou2026overcomingcatastrophicforgettingvisual}.

\section{Method}
\label{sec:method}

\subsection{Base--Overview--Focus Macro-Architecture}
\label{sec:bof}

As shown in Fig.~\ref{fig:architecture}(a), \modelname{} is organized into three coordinated subnetworks: the \emph{Base-Net}, the \emph{Overview-Net}, and the \emph{Focus-Net}. The Base-Net first extracts a hierarchy of local visual evidence. From its final feature map, the Overview-Net constructs a compact, low-resolution semantic reference, while the Focus-Net retains the spatially denser representation and progressively refines it with guidance from this overview. 
This macro-architecture organizes overview formation and detailed feature refinement into complementary pathways that remain closely integrated as the spatially detailed representation is progressively refined.

\begin{figure}[!t]
\centering
\includegraphics[width=\columnwidth]{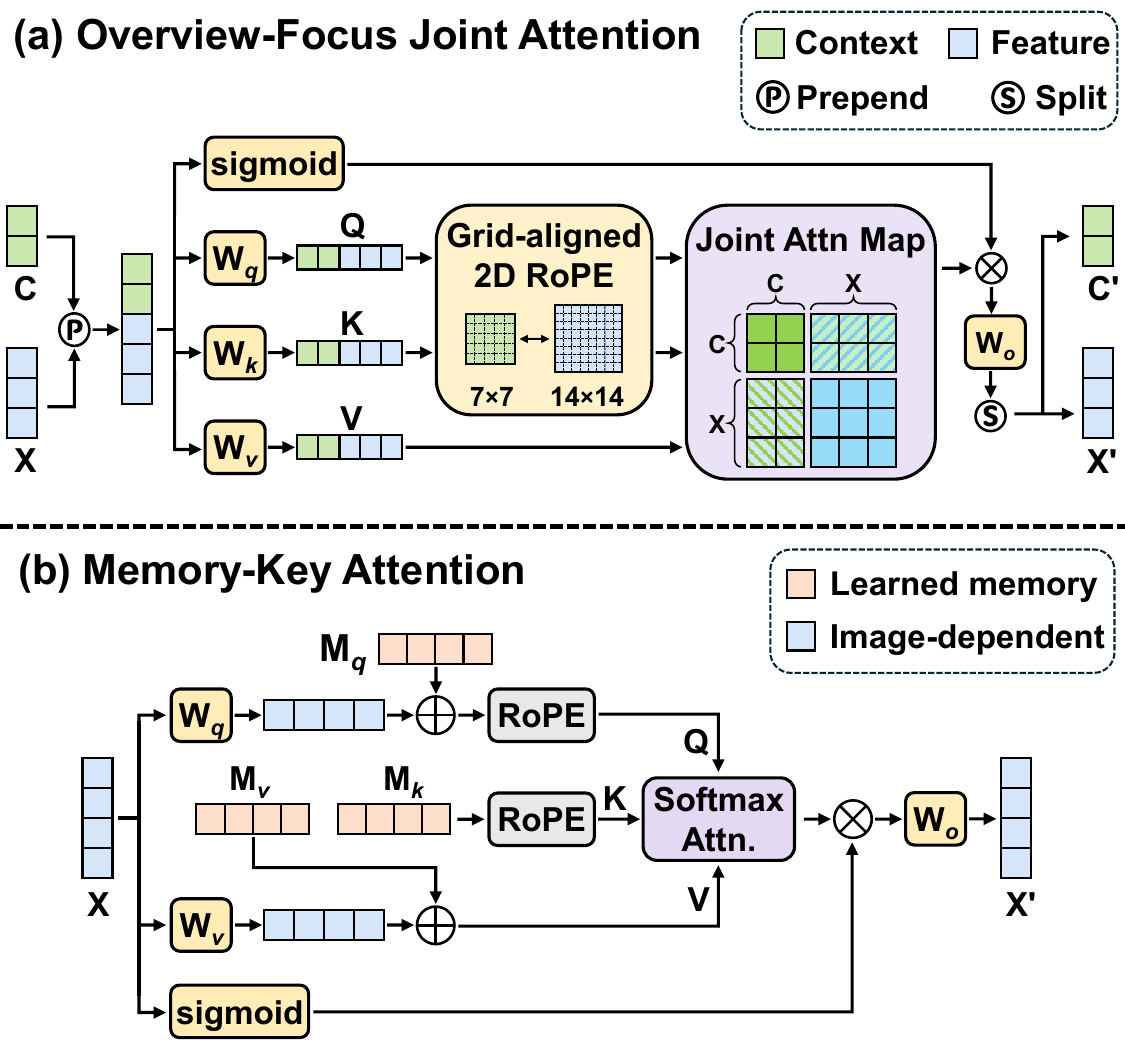}
\caption{Schematic diagrams of (a) Overview-Focus Joint Attention (OFJA) and (b) Memory-Key Attention (MKA).}
\label{fig:mixers}
\end{figure}

For a $224\times224$ input, the Base-Net produces feature maps at $56\times56$, $28\times28$, and $14\times14$. 
Its final feature retains the local structures needed for later refinement but may remain semantically ambiguous without broader context.
The Overview-Net downsamples this $14\times14$ feature into a $7\times7$ overview that preserves coarse spatial organization while efficiently associating contextual information with corresponding image regions.
The Focus-Net branches from the original $14\times14$ Base-Net feature and refines it jointly with the overview guidance. It later downsamples its own feature to $7\times7$, whereas the Overview-Net feature remains at $7\times7$ throughout Focus-Net stages. Thus, the Overview-Net provides a persistent semantic reference while the Focus-Net retains the denser evidence required to resolve local structure.

Let input image $I\in\mathbf{R}^{3\times H\times W}$. The resulting flow is
\begin{equation}
B=\Phi_{\mathrm{base}}(I),\qquad
O^{0}=\Phi_{\mathrm{over}}(B),\qquad
F^{0}=B,
\label{eq:bof}
\end{equation}
followed by coupled focus updates
\begin{equation}
(F^{\ell+1},O^{\ell+1})
=\mathcal{G}_{\ell}(F^{\ell},O^{\ell}),\qquad
\hat{y}=H_{\mathrm{task}}(F^{L}),
\label{eq:bof_focus}
\end{equation}

where $\Phi_{\mathrm{base}}$ and $\Phi_{\mathrm{over}}$ denote the Base-Net and Overview-Net, $\mathcal{G}_{\ell}$ is the $\ell$-th coupled Focus-Net update, and $B$, $O^{\ell}$, and $F^{\ell}$ are the base, overview, and focus features. Each update jointly refines $F^{\ell}$ and $O^{\ell}$, and the final focus feature $F^{L}$ is passed to the task head $H_{\mathrm{task}}$.

\subsection{Overview-Focus Joint Attention}
\label{sec:ofja}

To ensure efficient bidirectional exchange between the global overview feature and local focus feature, we apply Overview-Focus Joint Attention (OFJA), as shown in Fig.~\ref{fig:mixers}(a).
Consider a normalized focus branch $X\in\mathbf{R}^{C_o\times H_f\times W_f}$ and an overview feature $O\in\mathbf{R}^{C_o\times H_o\times W_o}$, where $H_o=W_o=7$ for $224\times224$ inputs. After flattening the spatial dimensions, OFJA prepends the overview tokens to the focus tokens,
\begin{equation}
S=[\mathrm{vec}(O);\mathrm{vec}(X)]
   \in\mathbf{R}^{(N_o+N_f)\times C_o},
\label{eq:ofja_sequence}
\end{equation}
where $N_o=H_oW_o$ and $N_f=H_fW_f$. We project this joint sequence into queries, keys, and values:
\begin{equation}
Q=W_qS,\qquad K=W_kS,\qquad V=W_vS.
\label{eq:ofja_qkv}
\end{equation}
Let $\Pi$ denote the coordinates assigned to the concatenated sequence. We obtain $\widetilde{Q}=\mathrm{RoPE}(Q;\Pi)$ and $\widetilde{K}=\mathrm{RoPE}(K;\Pi)$ by applying coordinate-aligned two-dimensional RoPE~\citep{su2024roformer} to $Q$ and $K$. Each attention head then computes
\begin{equation}
A=\mathrm{Softmax}\!\left(\frac{\widetilde{Q}\widetilde{K}^{\top}}
{\sqrt{d_h}}\right)V,
\ \ 
Y=W_o\!\left(A\odot\sigma(W_gS)\right),
\label{eq:ofja_attention}
\end{equation}
where $d_h$ is the head dimension and $\sigma(W_gS)$ is an input-dependent attention gate. Splitting $Y$ at the original sequence boundary produces the new overview and focus features $(O_{\mathrm{OFJA}},X_{\mathrm{OFJA}})$. 
OFJA jointly updates the overview and focus representations within a shared attention map, allowing the overview tokens to aggregate dense visual evidence and the focus tokens to receive overview-guided information.

\paragraph{Coordinate alignment across resolutions.}
Overview and focus tokens use different resolutions. Using the native coordinates of both tokens directly would leave the $7\times7$ overview positions expressed on a different coordinate scale from the $14\times14$ focus positions. OFJA instead expresses overview locations in the coordinate system of the current focus feature. For an overview grid of size $H_o\times W_o$ and a focus grid of size $H_f\times W_f$, overview location $(i,j)$ is assigned
\begin{equation}
\pi_o(i,j)=
\left(
  (i+\frac{1}{2})\frac{H_f}{H_o}-\frac{1}{2},
  (j+\frac{1}{2})\frac{W_f}{W_o}-\frac{1}{2}
\right).
\label{eq:overview_coordinates}
\end{equation}
Focus tokens retain their native coordinates. Both token sets then use the same learned two-dimensional RoPE frequencies. This mapping aligns the center of each overview region with the corresponding focus-map region without interpolating the overview feature. 
Accordingly, the mapping aligns the $7\times7$ overview grid with the $14\times14$ focus grid in the first focus stage and establishes a one-to-one coordinate correspondence when both grids are $7\times7$ in the second stage.

\begin{table}[!t]
\centering
{\small\setlength{\tabcolsep}{1.244mm}
\begin{tabular}{cllrrrrr}
\toprule
 & Model & Venue & \#F & \shortstack[r]{GPU\\Lat} & \shortstack[r]{CPU\\Lat} & \#P & Acc. \\
\midrule
\multirow{15}{*}{\rotatebox[origin=c]{90}{$0{\sim}0.9$ GFLOPs}} & EdgeViT-XXS & ECCV'22 & 0.6 & 56 & 12 & 4.1 & 74.4 \\
 & VAN-B0 & CVM'23 & 0.9 & 86 & 13 & 4.1 & 75.4 \\
 & GmNet-S1 & ICLR'26 & 0.6 & 54 & 7 & 3.7 & 75.5 \\
 & FastViT-T8 & ICCV'23 & 0.7 & 39 & 8 & 3.6 & 75.6 \\
 & H-GPE-T & arXiv'26 & 0.5 & -- & -- & 2.6 & 76.6 \\
 & MicroViTv2-S3 & ICIP'26 & 0.7 & 32 & 6 & 17.0 & 77.4 \\
 & FAT-B0 & NIPS'23 & 0.7 & 81 & 15 & 4.5 & 77.6 \\
 & MobileViGv2-T & CVPR'24 & 0.6 & 58 & 10 & 5.7 & 77.7 \\
 & LSNet-S & CVPR'25 & 0.5 & 43 & -- & 16.1 & 77.8 \\
 & EFormerV2-S1 & ICCV'23 & 0.7 & 448 & 11 & 6.2 & 77.9 \\
 & E-ConvNeXt-Mi & arXiv'25 & 0.9 & 74 & -- & 7.6 & 78.3 \\
 & GmNet-S2 & ICLR'26 & 0.9 & 69 & 7 & 6.2 & 78.3 \\
 & EMO-5M & ICCV'23 & 0.9 & 97 & 24 & 5.1 & 78.4 \\
 & CARE-S0 & CVPR'25 & 0.7 & 60 & 13 & 7.3 & 78.4 \\
\rowcolor{OverLoCKRow}
 & \textbf{\modelname-T} & -- & 0.8 & 53 & 10 & 7.6 & \textbf{79.2} \\
\midrule
\multirow{15}{*}{\rotatebox[origin=c]{90}{$1{\sim}1.5$ GFLOPs}} & EdgeViT-XS & ECCV'22 & 1.1 & 72 & 15 & 6.8 & 77.5 \\
 & RepViT-M1.0 & CVPR'24 & 1.1 & 76 & 13 & 6.9 & 78.6 \\
 & EMO-6M & ICCV'23 & 1.0 & 100 & 25 & 6.1 & 79.0 \\
 & H-GPE-S & arXiv'26 & 1.5 & -- & -- & 6.1 & 79.1 \\
 & NaLaFormer-XT & ICML'26 & 1.0 & -- & -- & 8.0 & 79.1 \\
 & GmNet-S3 & ICLR'26 & 1.2 & 85 & 10 & 7.8 & 79.3 \\
 & RepViT-M1.1 & CVPR'24 & 1.4 & 77 & 13 & 8.3 & 79.4 \\
 & CARE-S1 & CVPR'25 & 1.0 & 90 & 18 & 9.6 & 80.1 \\
 & FAT-B1 & NIPS'23 & 1.2 & 107 & 19 & 7.8 & 80.1 \\
 & CPolyNeXt-T & ICML'26 & 1.2 & 129 & 30 & 6.4 & 80.2 \\
 & LSNet-B & CVPR'25 & 1.3 & 64 & -- & 23.2 & 80.3 \\
 & EFormerV2-S2 & ICCV'23 & 1.3 & 363 & 19 & 12.7 & 80.4 \\
 & MobileViG-M & CVPR'23 & 1.5 & 86 & 16 & 14.1 & 80.6 \\
 & APolyNeXt-T & ICML'26 & 1.3 & 147 & 40 & 6.5 & 80.9 \\
\rowcolor{OverLoCKRow}
 & \textbf{\modelname-S} & -- & 1.4 & 71 & 15 & 13.0 & \textbf{81.2} \\
\midrule
\multirow{15}{*}{\rotatebox[origin=c]{90}{$1.5+$ GFLOPs}} & E-ConvNeXt-T & arXiv'25 & 2.0 & 132 & -- & 13.2 & 80.6 \\
 & EdgeViT-S & ECCV'22 & 1.9 & 107 & 24 & 11.1 & 81.0 \\
 & VAN-B1 & CVM'23 & 2.5 & 145 & 21 & 13.9 & 81.1 \\
 & RepViT-M1.5 & CVPR'24 & 2.3 & 128 & 23 & 14.1 & 81.2 \\
 & CrossFormer-T & ICLR'22 & 2.9 & 113 & 32 & 27.8 & 81.5 \\
 & GmNet-S4 & ICLR'26 & 2.7 & 140 & 21 & 17.0 & 81.5 \\
 & MobileViGv2-M & CVPR'24 & 1.6 & 105 & 20 & 15.4 & 81.7 \\
 & FAT-B2 & NIPS'23 & 2.0 & 138 & 24 & 13.5 & 81.9 \\
 & E-ConvNeXt-S & arXiv'25 & 3.1 & 163 & -- & 19.4 & 81.9 \\
 & FLatten-Swin-T & ICCV'23 & 4.5 & 208 & 52 & 29.2 & 82.1 \\
 & ConvNeXt-T & CVPR'22 & 4.5 & 187 & 34 & 28.6 & 82.1 \\
 & FocalNet-T & NIPS'22 & 4.4 & 197 & 40 & 28.4 & 82.1 \\
 & PVT-v2-B2 & CVM'22 & 4.0 & 187 & 46 & 25.4 & 82.1 \\
 & CARE-S2 & CVPR'25 & 1.9 & 120 & 25 & 19.5 & 82.1 \\
\rowcolor{OverLoCKRow}
 & \textbf{\modelname-B} & -- & 2.2 & 108 & 22 & 19.6 & \textbf{82.5} \\
\bottomrule
\end{tabular}}
\caption{ImageNet-1K classification. \#F and \#P denote FLOPs (G) and parameters (M). Acc. is top-1 accuracy (\%). Latencies at $224^2$ are rounded to the nearest ms. GPU latency uses an NVIDIA H800 at batch size 512. CPU latency uses ONNX Runtime on an Intel Xeon CPU Max 9468 at batch size 1. EFormerV2 denotes EfficientFormerV2.}
\label{tab:cls}
\end{table}

\subsection{Memory-Key Attention}
\label{sec:mka}

To reduce computational complexity and strengthen the overview feature with reusable learned knowledge before it provides contextual guidance to the Focus-Net, we further introduce Memory-Key Attention (MKA), as shown in Fig.~\ref{fig:mixers}(b). 
In human visual perception, rapid perceptual assessment is not only informed by current sensory evidence but also by previously acquired visual experience, which provides stable references for interpreting recurring visual patterns~\cite{summerfield2014expectation,chun1998contextual}. Similarly, overview feature should summarize the current image while not being restricted to information reconstructed from that input alone. For lightweight backbones, repeatedly deriving all attention representations from narrow image features introduces unnecessary computation and limits the knowledge available for overview formation. Therefore, MKA reformulates attention for lightweight contextual perception by introducing image-independent memory that captures reusable global regularities across inputs. This reduces the cost of repeatedly deriving all attention representations from the current image, while augmenting its visual evidence and preserving the input-dependent representations needed to form a contextual overview.

For a flattened feature map $X \in \mathbf{R}^{N_o \times C_o}$, MKA forms
\begin{equation}
Q=W_qX+M_q,\quad K=M_k,\quad V=W_vX+M_v,
\label{eq:mka_qkv}
\end{equation}

where $M_q$, $M_k$, and $M_v$ are learned, head-specific spatial memory tensors. The key $K$ is entirely memory-based, whereas the query and value retain the image-dependent projections $W_qX$ and $W_vX$ and receive additive memory.

Applying RoPE yields $\widetilde{Q}=\mathrm{RoPE}(Q)$ and $\widetilde{K}=\mathrm{RoPE}(K)$, after which MKA computes

\begin{equation}
Y=W_o\!\left[
\mathrm{Softmax}\!\left(
\frac{\widetilde{Q}\widetilde{K}^{\top}}{\sqrt{d_h}}
\right)V
\odot\sigma(W_gX)
\right].
\label{eq:mka}
\end{equation}

The asymmetric memory design assigns memory according to the role of each attention component. 
The learned memory key tensor $M_k$ provides a set of head-specific spatial reference anchors that organize attention across the overview grid. 
Image-dependent queries match against these anchors to determine how the value features are aggregated, allowing the resulting overview to reflect both the visual content of the current input and the reusable global knowledge encoded in memory.
Meanwhile, the additive memories $M_q$ and $M_v$ further incorporate reusable learned knowledge into attention matching and feature aggregation, enriching the resulting overview representation.
Through its asymmetric memory design across queries, keys, and values, MKA combines reusable learned knowledge with input-dependent visual evidence to strengthen the representation capacity during adaptive overview formation, while removing the image-dependent key projection $W_kX$ to reduce computation.

When the runtime overview resolution differs from the parameter
resolution, $M_q$, $M_k$, and $M_v$ are bilinearly interpolated to the
current resolution before attention.

\begin{table*}[!t]
\centering
{
\small\normalfont
\setlength{\tabcolsep}{1.2mm}
\begin{tabular}{@{}c|c@{}}
\begin{tabular}[t]{lcccc}
\toprule
Backbone & \# F (G) & Lat. (ms) & \# P (M) & mIoU \\
\midrule
FastViT-SA12~(ICCV'23) & 8.0 & 86.3 & 10.9 & 38.0 \\
CARE-S0~(CVPR'25) & 3.8 & 78.6 & 7.3 & 38.5 \\
EdgeViT-XXS~(ECCV'22) & 3.2 & 80.9 & 4.1 & 39.7 \\
Agent-PVT-T~(ECCV'24) & 10.7 & 146.1 & 11.6 & 40.2 \\
PoolFormer-S24~(CVPR'22) & 17.7 & 148.0 & 21.4 & 40.3 \\
RepViT-M1.1~(CVPR'24) & 7.1 & 76.0 & 8.3 & 40.6 \\
CARE-S1~(CVPR'25) & 5.4 & 111.5 & 9.6 & 41.0 \\
Wave-MLP-T~(CVPR'22) & 12.9 & 310.6 & 17.2 & 41.2 \\
EdgeViT-XS~(ECCV'22) & 6.3 & 101.8 & 6.8 & 41.4 \\
FAT-B0~(NeurIPS'23) & 5.2 & 133.2 & 4.5 & 41.5 \\
\rowcolor{OverLoCKRow}\textbf{\modelname-T} & 4.4 & 83.7 & 7.6 & \textbf{41.9} \\
\midrule
\rowcolor{white}LSNet-B~(CVPR'25) & 6.2 & 71.9 & 23.2 & 43.0 \\
\rowcolor{OverLoCKRow}\textbf{\modelname-B-Downsample} & 5.5 & 76.5 & 19.8 & \textbf{43.7} \\

\bottomrule
\end{tabular}
&
\begin{tabular}[t]{lcccc}
\toprule
Backbone & \# F (G) & Lat. (ms) & \# P (M) & mIoU \\
\midrule
EFormerV2-S2~(ICCV'23) & 7.3 & 255.9 & 12.7 & 42.4 \\
PVTv2-B1~(CVM'22) & 12.8 & 157.1 & 14.0 & 42.5 \\
FAT-B1~(NeurIPS'23) & 8.1 & 175.7 & 7.8 & 42.9 \\
VAN-B1~(CVM'23) & 13.1 & 157.4 & 13.9 & 42.9 \\
RepViT-M1.5~(CVPR'24) & 12.1 & 128.4 & 14.1 & 43.6 \\
GmNet-S3~(ICLR'26) & 6.5 & 110.0 & 7.8 & 44.6 \\
\rowcolor{OverLoCKRow}\textbf{\modelname-S} & 7.6 & 101.1 & 13.0 & \textbf{44.8} \\
\rowcolor{white}
\midrule

CARE-S2~(CVPR'25) & 10.1 & 148.8 & 19.5 & 43.5 \\
PVTv2-B2~(CVM'22) & 24.3 & 276.2 & 25.4 & 45.2 \\
FAT-B2~(NeurIPS'23) & 13.3 & 205.1 & 13.5 & 45.4 \\
EdgeViT-S~(ECCV'22) & 10.7 & 153.5 & 11.1 & 45.9 \\
CrossFormer-S~(ICLR'22) & 29.6 & 243.2 & 27.8 & 46.0 \\
\rowcolor{OverLoCKRow}\textbf{\modelname-B} & 11.7 & 174.2 & 19.6 & \textbf{46.1} \\
\bottomrule
\end{tabular}
\end{tabular}
}
\caption{ADE20K semantic segmentation results with Semantic FPN. \# F and \# P denote the FLOPs and number of parameters respectively. Following common convention \cite{vasu2023fastvit,wang2025lsnet}, FLOPs and latency of backbone is tested at $512^2$ resolution. Latency is tested with batchsize of $256$ on Nvidia H800 GPU.}
\label{tab:seg}
\end{table*}

\subsection{Role-Aware Mixer Allocation and Block Design}
\label{sec:bof_block}
In vision backbones, early stages process high-resolution feature maps, where uniform local mixing efficiently extracts visual evidence. Later stages widen the representation, but applying global attention to every added channel would make this expansion disproportionately costly.
As shown in Fig.~\ref{fig:architecture}(b), \modelname{} therefore adopts role-specific mixer allocation across the Base, Overview, and Focus branches: dedicated channel subsets perform overview construction or overview--focus interaction, while the complementary channels preserve efficient convolutional modeling of local structure. 

The Base-Net uses Reparameterized Depthwise Convolution (RepDWConv) ~\citep{ding2021repvgg} for all token-mixing channels because its role is to extract local evidence at relatively high spatial resolutions. The Overview-Net divides its $C_o$ channels evenly between MKA, which organizes global semantic information, and RepDWConv, which preserves local spatial bias. The Focus-Net combines the Overview-Net feature with a spatially denser feature. To maintain efficient context interaction, its OFJA branch has the same width as the overview feature. For a Focus-Net feature of width $C_f$, we therefore allocate $C_o$ channels to OFJA and the remaining $C_f-C_o$ channels to RepDWConv:

\begin{equation}
F=[F^g,F^\ell],\qquad \dim(F^g)=C_o,
\label{eq:channel_partition}
\end{equation}
\begin{equation}
(F_{\mathrm{OFJA}}^g,O_{\mathrm{OFJA}})=\mathrm{OFJA}(F^g,O),
\end{equation}
\begin{equation}
F_{\mathrm{Rep}}^\ell=\mathrm{RepDWConv}(F^\ell).
\end{equation}

\begin{table*}[!t]
\centering
\begin{minipage}[t]{0.68\textwidth}
\vspace{0pt}
\centering
{
\small\normalfont
\setlength{\tabcolsep}{1mm}

\begin{tabular}{@{}l|ccc|cccccc@{}}
\toprule
Backbone & \begin{tabular}[c]{@{}c@{}}\# F \\ (G)\end{tabular} & \begin{tabular}[c]{@{}c@{}}Lat. \\ (ms)\end{tabular} & \begin{tabular}[c]{@{}c@{}}\# P \\ (M)\end{tabular} & $\mathrm{AP}^{b}$ & $\mathrm{AP}^{b}_{50}$ & $\mathrm{AP}^{b}_{75}$ & $\mathrm{AP}^{m}$ & $\mathrm{AP}^{m}_{50}$ & $\mathrm{AP}^{m}_{75}$ \\
\midrule
FastViT-SA12~(ICCV'23) & 8.0 & 86.3 & 10.9 & 38.9 & 60.5 & 42.2 & 35.9 & 57.6 & 38.1 \\
RepViT-M1.1~(CVPR'24) & 7.1 & 76.0 & 8.3 & 39.8 & 61.9 & 43.5 & 37.2 & 58.8 & 40.1 \\
VAN-B0~(CVM'23) & 4.5 & 110.5 & 4.1 & 40.2 & 62.6 & 44.4 & 37.6 & 59.6 & 40.4 \\
CARE-S0~(CVPR'25) & 3.8 & 78.6 & 7.3 & 40.3 & 62.2 & 43.8 & 36.8 & 58.8 & 39.2 \\
LSNet-B~(CVPR'25) & 6.2 & 71.9 & 23.2 & 40.8 & 63.4 & 44.0 & 37.8 & 60.5 & 40.1 \\
\rowcolor{OverLoCKRow}\textbf{\modelname-T} & 4.4 & 83.7 & 7.6 & \textbf{41.3} & \textbf{63.7} & \textbf{44.8} & \textbf{38.4} & \textbf{60.9} & \textbf{41.3} \\

\rowcolor{white}\midrule
CARE-S1~(CVPR'25) & 5.4 & 111.5 & 9.6 & 41.5 & 63.4 & 44.8 & 37.8 & 60.2 & 39.9 \\
RepViT-M1.5~(CVPR'24) & 12.1 & 128.4 & 14.1 & 41.6 & 63.2 & 45.3 & 38.6 & 60.5 & 41.5 \\
FastViT-SA24~(ICCV'23) & 15.3 & 149.2 & 20.6 & 42.0 & 63.5 & 45.8 & 38.0 & 60.5 & 40.5 \\
GmNet-S3~(ICLR'26) & 6.5 & 110.0 & 7.8 & 42.2 & 63.4 & 46.7 & 40.1 & 61.2 & 42.9 \\
EFormerV2-S2~(ICCV'23) & 7.3 & 255.9 & 12.7 & 43.4 & 65.4 & 47.5 & 39.5 & 62.4 & 42.2 \\
\rowcolor{OverLoCKRow}\textbf{\modelname-S} & 7.6 & 101.1 & 13.0 & \textbf{43.9} & \textbf{66.2} & \textbf{47.9} & \textbf{40.3} & \textbf{63.2} & \textbf{43.3} \\

\rowcolor{white}\midrule
CARE-S2~(CVPR'25) & 10.1 & 148.8 & 19.5 & 43.1 & 64.4 & 47.0 & 39.0 & 61.6 & 41.9 \\
PyramidTNT-S~(NeurIPS’21) & 14.6 & 216.8 & 32.0 & 43.4 & 65.3 & 47.3 & 39.5 & 62.3 & 42.2 \\
Swin-T~(ICCV'21) & 24.2 & 261.2 & 28.3 & 43.7 & 66.6 & 47.7 & 39.8 & 63.3 & 42.7 \\
SLAB-Swin-T~(ICML'24) & 24.2 & 332.7 & 29.2 & 43.9 & 66.5 & 48.1 & 40.1 & 63.3 & 43.1 \\
FLatten-Swin-T~(ICCV'23) & 24.2 & 359.9 & 29.2 & 44.2 & 67.3 & 48.5 & 40.2 & 63.8 & 43.0 \\
\rowcolor{OverLoCKRow}\textbf{\modelname-B} & 11.7 & 174.2 & 19.6 & \textbf{44.7} & \textbf{67.7} & \textbf{48.8} & \textbf{41.1} & \textbf{64.3} & \textbf{44.2} \\
\bottomrule
\end{tabular}
}
\caption{COCO object detection and instance segmentation results. 
Following common convention \cite{vasu2023fastvit,wang2025lsnet}, FLOPs and latency of backbone are tested at $512^2$ resolution. Latency is tested with batchsize of $256$ on Nvidia H800 GPU. 
}
\label{tab:det}
\end{minipage}\hfill
\begin{minipage}[t]{0.30\textwidth}
\vspace{0pt}
\centering
\begin{minipage}[t]{\linewidth}
\centering
{
\small\normalfont
\setlength{\tabcolsep}{2.2pt}
\renewcommand{\arraystretch}{1.04}
\begin{tabular}{@{}lcccc@{}}
\toprule
Design & \shortstack{\# F\\(G)} & \shortstack{Lat.\\(ms)} & \shortstack{Acc.\\(\%)} & mIoU \\
\midrule
Channel Concat & 0.8 & 69.9 & 76.3 & 34.8 \\
GPM & 0.8 & 95.6 & 76.3 & 36.3 \\
FASA & 0.9 & 112.0 & 76.5 & 36.9 \\
LS Conv & 0.8 & 73.8 & 76.9 & 38.5 \\
ContMix & 0.8 & 103.4 & 77.1 & 38.6 \\
\rowcolor{OverLoCKRow}OFJA (ours) & 0.8 & \textbf{53.1} & \textbf{77.3} & \textbf{38.8} \\
\bottomrule
\end{tabular}
}
\end{minipage}

\captionof{table}{Ablation study of different context-integration designs.}
\label{tab:context_integration}
\par\medskip

\begin{minipage}[t]{\linewidth}
\centering
{
\small\normalfont
\setlength{\tabcolsep}{2.2pt}
\renewcommand{\arraystretch}{1.04}
\begin{tabular}{@{}lcccc@{}}
\toprule
Step & \shortstack{\# F\\(G)} & \shortstack{Lat.\\(ms)} & \shortstack{Acc.\\(\%)} & mIoU \\
\midrule
Plain Net & 0.9 & 45.7 & 76.3 & 35.5 \\
w/ Large RepConv & 1.0 & 49.4 & 76.6 & 36.0 \\
w/ OFJA Context & 0.9 & 55.4 & 76.8 & 37.4 \\
Split Context & 0.8 & 50.1 & 77.0 &  38.6 \\
w/o Context FFN & 0.8 & 48.9 & 77.0 & 38.6 \\
w/ MKA & 0.9 & 59.3 & 77.2 & 38.7 \\
\rowcolor{OverLoCKRow} Split MKA (final) & 0.8 & 53.1 & \textbf{77.3} & \textbf{38.8}\\
\bottomrule
\end{tabular}
}
\end{minipage}
\captionof{table}{Incremental design roadmap to the final \modelname{} configuration.}
\label{tab:design_roadmap}
\end{minipage}
\end{table*}

The newly generated focus features $F_{\mathrm{OFJA}}^g$ and $F_{\mathrm{Rep}}^\ell$ are concatenated to form the Focus-Net mixer output. This role-specialized allocation widens the late-stage representation with convolutional channels while retaining global interaction only in the context-compatible branch.

All blocks in \modelname{} share the same scaffold. 
Each input feature is first normalized by Group Normalization~\citep{wu2018group}, processed by its network-specific token mixer, and refined by a squeeze-and-excitation (SE) layer~\citep{hu2018senet}. The resulting feature then enters a channel-mixing block comprising Group Normalization~\citep{wu2018group} and a two-layer ConvFFN. 
During the Focus-Net stages, the overview feature is no longer processed by a separate ConvFFN channel mixer, as the projections and joint update within OFJA already transform its channel representation while integrating information from the focus feature.

\subsection{Architectural Details}
\label{sec:architectural_details}

Table~\ref{tab:arch} gives the complete stage configuration of the \modelname{} Tiny, Small,
and Base models, including spatial resolution, token mixer, convolutional
kernel, number of blocks, and channel width.

\paragraph{Stem and Base-Net.}
The stem contains two $3\times3$ stride-$2$ reparameterizable full-convolution (RepFullConv) layers, which reduce the
input to $\frac{H}{4}\times\frac{W}{4}$ while expanding the feature width. The
Base-Net then extracts local visual evidence through three reparameterizable depthwise convolution (RepDWConv) stages.
The first Base-Net stage preserves the
$\frac{H}{4}\times\frac{W}{4}$ resolution. The second and third stages
progressively downsample the feature to
$\frac{H}{8}\times\frac{W}{8}$ and
$\frac{H}{16}\times\frac{W}{16}$, respectively. Every Base-Net stage contains
two blocks in all three model sizes. The larger models increase the channel
widths and use larger RepDWConv kernels, strengthening local aggregation
without introducing global attention at these relatively high resolutions.

\paragraph{Overview-Net.}
The Overview-Net further reduces the Base-Net feature to the compact
$\frac{H}{32}\times\frac{W}{32}$ grid, corresponding to $7\times7$ tokens for
a $224\times224$ input. The overview representation has 128 channels in the
Tiny and Small models and 160 channels in the Base model. The Tiny model uses
one overview block, while the Small and Base models use two. Within each block,
the channels are divided evenly between MKA and RepDWConv: MKA organizes
long-range semantic context using the learned memory, while RepDWConv preserves
a complementary local spatial pathway. Thus, overview construction is
performed only after the representation has reached a low spatial resolution.

\paragraph{Focus-Net.}
The first Focus-Net stage revisits the spatially denser
$\frac{H}{16}\times\frac{W}{16}$ Base-Net feature under guidance from the
compact overview. The second Focus-Net stage then operates at
$\frac{H}{32}\times\frac{W}{32}$. Each Focus-Net stage contains four blocks in
the Tiny model, six in the Small model, and eight in the Base model. In the
first stage, the Tiny and Small models use 192 channels, while the Base model
uses 224 channels. The second stage expands the representation to 256 channels
in the Tiny model, 320 in the Small model, and 352 in the Base model. In every
focus block, the OFJA branch has the same width as the overview feature,
ensuring shape-compatible bidirectional interaction. The remaining focus
channels use RepDWConv and retain an efficient convolutional path.
Consequently, widening the focus representation does not require applying joint
attention to every channel.

\paragraph{Shared block design.}
All three model sizes use the same residual-block scaffold. 
Scaling from the Tiny model to the Base model primarily increases late-stage depth, channel width, and kernel size while keeping the overview grid compact and the OFJA width tied to the overview width. This allocation concentrates contextual interaction in the branches that consume overview guidance and reserves inexpensive convolutional processing for the remaining channels.

\section{Experiments}

\begin{table*}[t]
\centering

{
\small\normalfont
\setlength{\tabcolsep}{4pt}
\renewcommand{\arraystretch}{1.18}
\setlength{\extrarowheight}{1.5pt}

\begin{tabular}{l c l c c c}
\toprule
\textbf{Stage}
& \textbf{Resolution}
& \textbf{Mixer}
& \textbf{Kernel (T/S/B)}
& \textbf{Blocks (T/S/B)}
& \textbf{Channels (T/S/B)} \\
\midrule

Stem-1
& $\frac{H}{2}\times\frac{W}{2}$
& RepFullConv
& $3/3/3$
& --
& $24/32/32$ \\

Stem-2
& $\frac{H}{4}\times\frac{W}{4}$
& RepFullConv
& $3/3/3$
& --
& $48/64/64$ \\

\midrule

Base-1
& $\frac{H}{4}\times\frac{W}{4}$
& RepDWConv
& $7/9/13$
& $2/2/2$
& $48/64/64$ \\

Base-2
& $\frac{H}{8}\times\frac{W}{8}$
& RepDWConv
& $7/9/13$
& $2/2/2$
& $64/128/128$ \\

Base-3
& $\frac{H}{16}\times\frac{W}{16}$
& RepDWConv
& $7/9/13$
& $2/2/2$
& $192/192/224$ \\

\midrule

Overview
& $\frac{H}{32}\times\frac{W}{32}$
& MKA $+$ RepDWConv
& $7/7/11$
& $1/2/2$
& $128/128/160$ \\

\midrule

Focus-1
& $\frac{H}{16}\times\frac{W}{16}$
& OFJA $+$ RepDWConv
& $7/9/11$
& $4/6/8$
& $192/192/224$ \\

Focus-2
& $\frac{H}{32}\times\frac{W}{32}$
& OFJA $+$ RepDWConv
& $7/7/11$
& $4/6/8$
& $256/320/352$ \\

\bottomrule
\end{tabular}
}
\caption{
Architecture details of LOL-T/S/B. Slash-separated entries correspond to Tiny/Small/Base model. The kernel column reports the RepDWConv kernel size in each stage. All stem and downsampling RepFullConv layers use reparameterizable $3\times3$ kernels with stride 2. In the Overview-Net, channels are split evenly between MKA and RepDWConv. In the Focus-Net, the OFJA channel width always matches the overview channel width, while the remaining channels use an efficient depthwise reparameterizable convolution (RepDWConv) pathway.
}
\label{tab:arch}
\end{table*}

\subsection{Image Classification}

\paragraph{Implementation Details.}
For image classification, we train \modelname{} on ImageNet-1K~\cite{deng2009imagenet}, following previous training recipe~\cite{zhang2023emo,pan2022edgevit}.

\paragraph{Results.}
As shown in Table~\ref{tab:cls}, \modelname{} achieves the highest top-1 accuracy in all three model scales while retaining a clear efficiency advantage over the competitors. For models under 1 GFLOPs, \modelname-T reaches 79.2\% top-1 accuracy at 0.8 GFLOPs, surpassing CARE-S0 and EMO-5M by 0.8\%. Its latency of 53.1 ms is also 12\% lower than that of CARE-S0 and 45\% lower than that of EMO-5M. In the 1$\sim$1.5 GFLOPs regime, \modelname-S achieves 81.2\% accuracy, outperforming APolyNeXt-T by 0.3\% while reducing latency from 146.6 to 71.4 ms, corresponding to a 51\% reduction. At the larger scale, \modelname-B attains 82.5\% accuracy at 2.2 GFLOPs, exceeding the best competing result of 82.1\% by 0.4\%. Compared with CARE-S2, it further reduces latency by 10\%; compared with PVTv2-B2, it achieves 0.4\% higher accuracy while using 45\% fewer GFLOPs, 23\% fewer parameters, and 42\% lower latency. On the Intel Xeon CPU Max 9468 at batch size 1, \modelname-T/S/B run at 10/15/22 ms, respectively (Table~\ref{tab:cls}). Collectively, these results place the \modelname{} family on a consistently favorable accuracy--efficiency frontier across a broad range of computational budgets.

\subsection{Semantic Segmentation}

\paragraph{Implementation Details.}
For semantic segmentation, we use ADE20K~\cite{zhou2017scene}. ImageNet-1K pre-trained \modelname{} backbones are combined with Semantic FPN~\cite{kirillov2019panoptic} for training and evaluation, following the conventional setup~\cite{pan2022edgevit,wang2025lsnet}.

\paragraph{Results.}

As reported in Table~\ref{tab:seg}, \modelname{} consistently achieves the best mIoU across different model scales. \modelname-T obtains 41.9\% mIoU, exceeding FAT-B0 by 0.4\% while using 15\% fewer GFLOPs and 37\% lower latency. For a controlled comparison with LSNet-B under a similar computational and parameter budget, we additionally construct \modelname-B-Downsample. LSNet-B adopts a low-resolution processing regime that reduces the feature map to $H/8 \times W/8$ at the stem, rather than the conventional $H/4 \times W/4$. We approximate this regime by introducing an additional stride-2 spatial downsampling operation at the end of the original \modelname-B stem, while retaining nearly the same parameter count as the original \modelname-B. Under this setting, \modelname-B-Downsample reaches 43.7\% mIoU, outperforming LSNet-B by 0.7\% with 11\% fewer GFLOPs, 15\% fewer parameters, and comparable latency. \modelname-S achieves 44.8\% mIoU, surpassing GmNet-S3 by 0.2\% while reducing latency by 8\%. Finally, \modelname-B reaches 46.1\% mIoU and outperforms CrossFormer-S despite requiring 60\% fewer GFLOPs, 29\% fewer parameters, and 28\% lower latency. These results demonstrate that the representations learned by \modelname{} transfer effectively from classification to semantic segmentation.

\subsection{Object Detection and Instance Segmentation}

\paragraph{Implementation Details.}
To verify the dense prediction ability of \modelname{}, we train and evaluate detection and instance segmentation on COCO 2017 dataset~\cite{lin2014microsoft}.
We initialize the backbone from ImageNet-1K pre-training, and attach Mask R-CNN~\cite{he2017mask} as the detection and instance segmentation head, following the conventional setup~\cite{avery2024mobilevigv2,zhou2025care}.

\paragraph{Results.}
As shown in Table~\ref{tab:det}, \modelname{} consistently achieves the highest detection performance across all scales. \modelname-T achieves 41.3\% box AP and 38.4\% mask AP, outperforming the second-best LSNet-B by 0.5\% and 0.6\% respectively, while using only one-third of its parameters and 29\% fewer GFLOPs. \modelname-S reaches 43.9\% box AP and 40.3\% mask AP, improving EFormerV2-S2 by 0.5\% and 0.8\%, while reducing latency by 60\% at comparable GFLOPs and parameter count. At the larger scale, \modelname-B obtains 44.7\% box AP and 41.1\% mask AP, surpassing FLatten-Swin-T by 0.5\% and 0.9\% respectively, while using 52\% fewer GFLOPs, 33\% fewer parameters, and achieving 52\% lower latency.  These results further demonstrate that \modelname{} transfers effectively to dense prediction while retaining its efficiency.

\subsection{Ablation Study}

We conduct ablation studies to examine design choices in \modelname{}. In component ablations, we vary the investigated design choice within the \modelname-T architecture. Following commonly adopted practice~\cite{graham2021levit,li2023efficientformerv2,wang2025lsnet}, all variants are trained on ImageNet-1K for 100 epochs and subsequently trained on ADE20K semantic segmentation.

\paragraph{Context integration.}
Table~\ref{tab:context_integration} compares our OFJA with several alternative mechanisms for integrating the overview representation. Channel concatenation directly concatenates the overview and focus features along the channel dimension before feature fusion. We further replace OFJA with representative context-integration operators, including FASA from FAT~\cite{fan2023fat}, LS Conv from LSNet~\cite{wang2025lsnet}, ContMix from OverLoCK~\cite{lou2025overlock}, and GPM from H-GPE~\cite{xu2026hgpe}, while keeping the remaining architecture unchanged. At comparable GFLOP budgets, OFJA achieves the highest classification accuracy and mIoU among all variants while also delivering the lowest latency, demonstrating that joint attention between compact overview tokens and dense focus features enables more effective context integration with substantially lower inference overhead.

\paragraph{Design roadmap.}

Table~\ref{tab:design_roadmap} traces the incremental development from a lightweight Plain Net baseline to the final \modelname{} configuration. We begin with a RepViT-style baseline (Plain Net).
We first replace the original convolutional operators with large-kernel reparameterized convolutions (w/ Large RepConv), improving top-1 accuracy from 76.3\% to 76.6\%. Next, we introduce the Base--Overview--Focus architecture with full-channel OFJA, enabling explicit interaction between the overview and focus streams while keeping the remaining components unchanged (w/ OFJA Context). 
We then apply OFJA only to a subset of the focus channels whose width matches that of the overview feature (Split Context) and remove the separate FFN applied to the overview stream (w/o Context FFN), this further improves accuracy to 77.0\% while reducing computational overhead. 
Finally, we replace the convolutional overview mixer with MKA (w/ MKA) and partition the overview channels between MKA and reparameterized convolution (Split MKA), yielding the final configuration with 77.3\% top-1 accuracy. 
A similar improvement is observed in semantic segmentation, where mIoU progressively increases from 35.5\% to 38.8\% across the  roadmap.

\paragraph{Matched OverLoCK comparison.}
Table~\ref{tab:v2-controls} compares LOL-T with a budget-matched version of
OverLoCK. Both models use 0.8 GFLOPs and 7.6M parameters. Matched
OverLoCK reaches 76.4\% top-1 accuracy and 37.9\% mIoU at 272 ms. LOL-T reaches 77.3\%
top-1 accuracy and 38.8\% mIoU at 53 ms, improving both scores by 0.9\%.
The measured batch latency of Matched OverLoCK is about $5.1\times$ that of LOL-T.
\par
\noindent\begin{minipage}{\columnwidth}
\centering
{\small\setlength{\tabcolsep}{2pt}
\begin{tabular}{@{}lcccc@{}}\toprule
Architecture & \# F (G) & Lat. (ms) & Acc. (\%) & mIoU \\
\midrule
Matched OverLoCK & 0.8 & 272 & 76.4 & 37.9\\
\rowcolor{OverLoCKRow}LOL-T & 0.8 & 53 & 77.3 & 38.8\\
\bottomrule\end{tabular}}
\captionof{table}{Comparison with budget-matched OverLoCK.}\label{tab:v2-controls}
\end{minipage}\par

\paragraph{Overview--focus interaction.}
Table~\ref{tab:v2-ofja} separates the fusion operator from the direction of information exchange.
Channel Add sums the resized, normalized overview with the focus and reaches 34.2\% mIoU.
Channel Concat stacks the same features and restores the width with a $1\times1$ projection,
reaching 34.8\%. Linear replaces softmax with linear
attention~\citep{katharopoulos2020transformersrnnsfastautoregressive}. SRA reduces keys and
values by a ratio of 2 at $14\times14$ and 1 at $7\times7$. MILA uses Mamba-inspired linear
attention~\citep{han_demystify_2024} and reaches 38.5\% mIoU. CrossViT-style cross-scale
attention reaches 77.0\% top-1 accuracy at 197 ms.

O$\to$F updates only the focus and reaches 37.7\% mIoU. F$\to$O updates only the overview and
reaches 38.3\%. Both take 52 ms. Full OFJA updates both streams and achieves 77.3\% top-1
accuracy and 38.8\% mIoU at 53 ms.
\par
\noindent\begin{minipage}{\columnwidth}
\centering
{\small\setlength{\tabcolsep}{2pt}
\begin{tabular}{@{}lcccc@{}}\toprule
Interaction & \# F (G) & Lat. (ms) & Acc. (\%) & mIoU \\
\midrule
Channel Add & 0.8 & 48 & 76.1 & 34.2 \\
Channel Concat & 0.8 & 70 & 76.3 & 34.8 \\
Linear & 0.8 & 49 & 76.6 & 37.7 \\
SRA & 0.8 & 54 & 76.7& 38.4 \\
MILA & 0.8 & 62 & 77.0 & 38.5 \\
O$\to$F only & 0.8 & 52 & 76.5 & 37.7 \\
F$\to$O only & 0.8 & 52 & 76.9 & 38.3 \\
CrossViT-style & 0.9 & 197 & 77.0 & 38.1 \\
\rowcolor{OverLoCKRow}OFJA (ours) & 0.8 & 53 & \textbf{77.3} & \textbf{38.8} \\
\bottomrule\end{tabular}}
\captionof{table}{Overview--focus interaction mechanisms.}\label{tab:v2-ofja}
\end{minipage}\par

\paragraph{Overview-Net mixers.}
Table~\ref{tab:v2-mka} varies the Overview-Net attention mixer at 0.8 GFLOPs. MILA uses
Mamba-inspired linear attention and reaches 76.8\% top-1 accuracy
and 38.3\% mIoU at 53 ms. Linear uses linear attention and gives 77.0\% and 37.7\% at 53
ms. Softmax uses standard scaled dot-product attention~\citep{vaswani2023attentionneed} across the overview tokens and gives
77.0\% and 38.6\% at 54 ms. SRA spatially reduces keys and values by a ratio of
2 and gives 77.1\% and 38.5\% at 53 ms.

MKA constructs image-independent keys and adds head-specific memories to image-dependent
queries and values. It reaches 77.3\% top-1 accuracy and 38.8\% mIoU at 53 ms, improving each
metric by 0.2\% over the strongest respective alternative.
\par
\noindent\begin{minipage}{\columnwidth}
\centering
{\small\setlength{\tabcolsep}{2pt}
\begin{tabular}{@{}lcccc@{}}\toprule
Mixer & \# F (G) & Lat. (ms) & Acc. (\%) & mIoU \\
\midrule
MILA & 0.8 & 53 & 76.8 & 38.3 \\
Linear & 0.8 & 53 & 77.0 & 37.7 \\
Softmax & 0.8 & 54 & 77.0 & 38.6 \\
SRA & 0.8 & 53 & 77.1 & 38.5 \\
\rowcolor{OverLoCKRow}MKA (ours) & 0.8 & 53 & \textbf{77.3} & \textbf{38.8} \\
\bottomrule\end{tabular}}
\captionof{table}{Attention mixers in the Overview-Net.}\label{tab:v2-mka}
\end{minipage}\par

\subsection{High-Resolution Inference}
Table~\ref{tab:inference-384} tests higher-resolution ImageNet-1K
inference. For LOL we bilinearly interpolate the learned query, key,
and value memories to the new overview grid and reuse the pretrained classifier. We group the models by scale and report top-1 accuracy at a higher resolution of $384\times384$. In the first group, EMO-5M gives 76.1\% and CARE-S0
gives 77.5\%. LOL-T reaches 78.5\%, a gain of 1.0\% over CARE-S0. In the second group,
MobileViG-M reaches 80.2\% and APolyNeXt-T
reaches 79.5\%. LOL-S gives 80.8\%, 0.6\% above MobileViG-M. In the third group,
PVT-v2-B2 gives 81.4\% and CARE-S2 gives 81.7\%.
LOL-B reaches 82.1\%, 0.4\% above CARE-S2. The three LOL variants are within 0.7\%, 0.4\%, and
0.4\% of their respective standard-resolution results.
\par
\noindent\begin{minipage}{\columnwidth}
\centering
{\small\setlength{\tabcolsep}{2pt}
\begin{tabular}{lrlrlr}\toprule
Model & \shortstack[r]{Acc.\\(\%)} & Model & \shortstack[r]{Acc.\\(\%)} & Model & \shortstack[r]{Acc.\\(\%)} \\
\cmidrule(lr){1-2}\cmidrule(lr){3-4}\cmidrule(lr){5-6}
EMO-5M & 76.1 & MobileViG-M & 80.2 & PVT-v2-B2 & 81.4 \\
CARE-S0 & 77.5 & APolyNeXt-T & 79.5 & CARE-S2 & 81.7 \\
\rowcolor{OverLoCKRow}\textbf{LOL-T} & \textbf{78.5} & \textbf{LOL-S} & \textbf{80.8} & \textbf{LOL-B} & \textbf{82.1} \\
\bottomrule\end{tabular}}
\captionof{table}{ImageNet-1K top-1 accuracy (\%) at $384\times384$.}\label{tab:inference-384}
\end{minipage}\par

\subsection{Frozen-Backbone Transfer to CUB-200}
Table~\ref{tab:cub-transfer} compares frozen ImageNet-1K backbones on Caltech-UCSD Birds 200 (CUB-200) dataset~\citep{399}. We train only
the classifier for 60 epochs with a learning rate of $10^{-3}$. The pretrained parameters
remain fixed, including the MKA memories in LOL-T.
With task-specific updates confined to the classifier, this protocol tests how well each
frozen representation supports fine-grained recognition.

CARE-S0 provides a compact linear-attention baseline and reaches 68.5\%.
GmNet-S3 provides a gating-based baseline and reaches 70.4\%.
EMO-5M reaches 72.2\% and is the strongest of the three baselines. LOL-T
reaches 74.8\%, a gain of 2.6\% over EMO-5M with the same classifier-training protocol. It
also has the lowest reported GPU latency in the group at the common cost-measurement resolution
of $224\times224$.
\par
\noindent\begin{minipage}{\columnwidth}
\centering
{\small\setlength{\tabcolsep}{2pt}
\begin{tabular}{@{}lrrr@{}}\toprule
Model & \#F (G) & Lat. (ms) & Top-1 (\%) \\
\midrule
CARE-S0 & 0.7 & 60 & 68.5 \\
GmNet-S3 & 1.2 & 85 & 70.4 \\
EMO-5M & 0.9 & 97 & 72.2 \\
\rowcolor{OverLoCKRow}\textbf{LOL-T} & 0.8 & 53 & \textbf{74.8} \\
\bottomrule\end{tabular}}
\captionof{table}{Frozen-backbone classification on CUB-200. FLOPs and GPU latency are measured at $224\times224$.}\label{tab:cub-transfer}
\end{minipage}\par

\section{Conclusion}

In this work, we present \modelname{}, a lightweight backbone family that strengthens representation capacity through overview-guided context integration. By forming a compact overview and retaining it as contextual guidance for subsequent feature refinement, \modelname{} better preserves semantic context and fine spatial details under tight computational budgets. 
Results across classification and dense prediction tasks demonstrate favorable accuracy--efficiency trade-offs, supporting overview-guided context integration as an effective design principle for lightweight vision backbones.

\FloatBarrier

\section*{Acknowledgments}
The work was supported by the Hong Kong PhD Fellowship.

{\small
\bibliography{aaai2027}
}

\clearpage
\section{Supplementary Material}

\subsection{Additional Ablation Studies}
\label{sec:more_ablations}

\paragraph{MKA memory controls.}
Table~\ref{tab:v2-mka-memory} isolates MKA's memory design. Standard K restores image-dependent
keys and reaches 37.9\% mIoU. Learned K only retains the memory keys and drops both additive
memories, giving 37.5\%. No $M_q$ removes only the query memory and gives 38.4\%. No $M_v$
removes only the value memory and gives 38.6\%. Shared-head memory ties the parameters across
heads and reaches 37.8\%. Fixed positional parameters test position-based parameterization and reach 37.5\% mIoU.
Perceiver-style draws on latent queries, Prefix-style on learned prefixes, and TransNeXt-style
on learned affinity terms. They reach 36.1\%, 38.1\%, and 37.9\% mIoU, respectively. Half and
double memory vary the default size and give 38.6\% and 38.3\%. Full MKA combines head-specific
keys with both additive memories and gives 77.3\% top-1 accuracy and 38.8\% mIoU at 53 ms. Doubling the memory also costs 1 ms more than the default.
\par
\noindent\begin{minipage}{\columnwidth}
\centering
{\small\setlength{\tabcolsep}{2pt}
\begin{tabular}{@{}lcccc@{}}\toprule
Memory variant & \# F (G) & Lat. (ms) & Acc. (\%) & mIoU \\
\midrule
Standard K & 0.8 & 55 & 76.9 & 37.9 \\
Learned K only & 0.8 & 51 & 77.0 & 37.5 \\
No $M_q$ & 0.8 & 52 & 77.1 & 38.4 \\
No $M_v$ & 0.8 & 52 & 77.1 & 38.6 \\
Shared-head memory & 0.8 & 53 & 76.7 & 37.8 \\
Fixed positional param. & 0.8 & 53 & 76.6 & 37.5 \\
Perceiver-style & 0.8 & 56 & 76.5 & 36.1 \\
Prefix-style & 0.8 & 57 & 77.1 & 38.1 \\
TransNeXt-style & 0.8 & 76 & 76.9 & 37.9 \\
Half memory & 0.8 & 53 & 77.0 & 38.6 \\
Double memory & 0.8 & 54 & 77.2 & 38.3 \\
\rowcolor{OverLoCKRow}MKA (ours) & 0.8 & 53 & \textbf{77.3} & \textbf{38.8} \\
\bottomrule\end{tabular}}
\captionof{table}{Memory controls in MKA.}\label{tab:v2-mka-memory}
\end{minipage}\par

\paragraph{Architecture variants.}
Table~\ref{tab:v2-architecture-variants} compares alternate ways to construct or remove the overview pathway. The ordinary two-branch control keeps the overview and focus branches and
replaces MKA and OFJA with standard attention. It reaches 76.7\% top-1 accuracy and 36.1\%
mIoU at 51 ms. The single-stream control removes the Overview-Net and uses standard
attention in place of OFJA, giving 76.5\% and 36.7\% at 51 ms. The Mobile-Former-style control is inspired by the exchange between a convolutional stream
and a small set of global tokens in Mobile-Former. It reaches
76.8\% top-1 accuracy and 37.5\% mIoU at 85 ms. The SHViT-style control draws on single-head
attention for global mixing alongside local processing in
SHViT~\citep{yun2024shvitsingleheadvisiontransformer}. It gives 75.6\% top-1 accuracy and
36.2\% mIoU at 48 ms. The full LOL-T uses MKA to build the spatial overview and OFJA to
exchange information with the focus stream. It reaches 77.3\% top-1 accuracy and 38.8\%
mIoU at 53 ms.
\par
\noindent\begin{minipage}{\columnwidth}
\centering
{\small\setlength{\tabcolsep}{2pt}
\begin{tabular}{@{}lcccc@{}}\toprule
Architecture & \# F (G) & Lat. (ms) & Acc. (\%) & mIoU \\
\midrule
Ordinary two-branch & 0.8 & 51 & 76.7 & 36.1\\
Single stream & 0.8 & 51 & 76.5 & 36.7\\
Mobile-Former-style & 0.8 & 85 & 76.8 & 37.5\\
SHViT-style & 0.8 & 48 & 75.6 & 36.2\\
\rowcolor{OverLoCKRow}LOL-T & 0.8 & 53 & 77.3 & 38.8\\
\bottomrule\end{tabular}}
\captionof{table}{Architecture variants at matched FLOPs.}\label{tab:v2-architecture-variants}
\end{minipage}\par

\paragraph{Overview guidance at inference.}
Table~\ref{tab:v2-overview-controls} tests which overview signal a trained LOL-T supplies to
the Focus-Net at inference. Zero overview replaces the overview tensor with zeros, removing its
image content. It yields 75.1\% top-1 accuracy and 33.9\% mIoU. Shuffled overview supplies the
computed overview of a different image, retaining a context tensor while disrupting its
correspondence with the focus input. It yields 75.0\% and 33.9\%. Intact overview supplies the
overview of the same image and reaches 77.3\% and 38.8\%.

All three settings report 0.8 GFLOPs and 53 ms latency. Both perturbations reduce mIoU by 4.9\%. The shuffled control shows that a computed overview is most useful when it corresponds
to the image processed by the Focus-Net.
\par
\noindent\begin{minipage}{\columnwidth}
\centering
{\small\setlength{\tabcolsep}{2pt}
\begin{tabular}{@{}lcccc@{}}\toprule
Overview & \# F (G) & Lat. (ms) & Acc. (\%) & mIoU \\
\midrule
Zero overview & 0.8 & 53 & 75.1 & 33.9\\
Shuffled overview & 0.8 & 53 & 75.0 & 33.9\\
\rowcolor{OverLoCKRow}Intact overview (ours) & 0.8 & 53 & 77.3 & 38.8\\
\bottomrule\end{tabular}}
\captionof{table}{Overview perturbations at inference.}\label{tab:v2-overview-controls}
\end{minipage}\par

\paragraph{Overview-grid resolution.}
Table~\ref{tab:v2-grid} varies how many spatial tokens the overview supplies to the Focus-Net.
The $4\times4$ grid applies an extra stride-2 convolution to the $7\times7$ overview and tests
the strongest spatial compression. It reaches 76.8\% top-1 accuracy and 37.8\% mIoU at 51 ms.
The $5\times5$ grid tests an intermediate coarse setting and gives 76.7\% and 38.0\% at 51 ms.
The default $7\times7$ grid has 49 locations and gives 77.3\% and 38.8\% at 53 ms.

The $9\times9$ grid bilinearly interpolates the $7\times7$ overview features and yields 77.0\%
and 37.7\% at 59 ms. The $14\times14$ grid matches the spatial resolution of the first
Focus-Net stage for a standard input. It reaches 77.2\% and 38.5\% at 96 ms. The $7\times7$
result gives the strongest scores while keeping the token grid compact.
\par
\noindent\begin{minipage}{\columnwidth}
\centering
{\small\setlength{\tabcolsep}{2pt}
\begin{tabular}{@{}lcccc@{}}\toprule
Overview grid & \# F (G) & Lat. (ms) & Acc. (\%) & mIoU \\
\midrule
$4\times4$ & 0.8 & 51 & 76.8 & 37.8 \\
$5\times5$ & 0.8 & 51 & 76.7 & 38.0 \\
\rowcolor{OverLoCKRow}$7\times7$ (ours) & 0.8 & 53 & \textbf{77.3} & \textbf{38.8} \\
$9\times9$ & 0.9 & 59 & 77.0 & 37.7 \\
$14\times14$ & 0.9 & 96 & 77.2 & 38.5 \\
\bottomrule\end{tabular}}
\captionof{table}{Sensitivity to the spatial resolution of the overview.}\label{tab:v2-grid}
\end{minipage}\par

\paragraph{Positional alignment in OFJA.}
Table~\ref{tab:v2-ofja-position} varies the coordinates supplied to two-dimensional rotary
positional encoding in bidirectional OFJA. Native coordinates apply each
stream's own grid indices to the queries and keys. In the first Focus-Net stage, the same index
can therefore refer to different image locations on the $7\times7$ overview and $14\times14$
focus grids. This variant reaches 77.1\% top-1 accuracy and 38.6\% mIoU.

Aligned coordinates map the overview region centers into the focus coordinate system using
Equation~(\ref{eq:overview_coordinates}). The focus indices, token counts, and feature tensors
are preserved. The mapping is one-to-one in the final stage when both grids are $7\times7$.
Alignment raises top-1 accuracy and mIoU by 0.2\% each, with both variants running near 53
ms.
\par
\noindent\begin{minipage}{\columnwidth}
\centering
{\small\setlength{\tabcolsep}{2pt}
\begin{tabular}{@{}lcccc@{}}\toprule
Positional encoding & \# F (G) & Lat. (ms) & Acc. (\%) & mIoU \\
\midrule
Native coordinates & 0.8 & 53 & 77.1 & 38.6 \\
\rowcolor{OverLoCKRow}Aligned coordinates (ours) & 0.8 & 53 & \textbf{77.3} & \textbf{38.8} \\
\bottomrule\end{tabular}}
\captionof{table}{Coordinate alignment in OFJA.}\label{tab:v2-ofja-position}
\end{minipage}\par

\paragraph{Reparameterized-convolution kernel schedule.}
Table~\ref{tab:v2-kernel} varies the spatial support of RepDWConv, which uses structural
reparameterization. Each row specifies the three Base-Net kernels, the
Overview-Net kernel, and the two Focus-Net kernels, in that order.

The uniform $3\times3$ schedule uses the smallest tested receptive field at each stage and
yields 76.9\% top-1 accuracy and 38.0\% mIoU at 51 ms. Uniform $5\times5$ expands the support
across all stages and gives 77.0\% and 38.1\% at 52 ms. The default uniform $7\times7$
schedule reaches 77.3\% and 38.8\% at 53 ms. Uniform $9\times9$ expands the support further
and reaches 77.1\% and 38.3\% at 55 ms.

The first mixed schedule uses $5\times5$ only in Base-Net. It tests smaller kernels in the
feature extractor and gives 77.0\% and 38.5\% at 52 ms. The second uses $5\times5$ in Overview-Net and both Focus-Net stages, keeping the Base-Net kernels at $7\times7$. It gives 77.2\% and
38.5\% at 52 ms. The uniform $7\times7$ schedule gives the highest scores on both tasks among
the tested settings.
\par
\noindent\begin{minipage}{\columnwidth}
\centering
{\small\setlength{\tabcolsep}{2pt}
\begin{tabular}{@{}lcccc@{}}\toprule
Kernel schedule & \# F (G) & Lat. (ms) & Acc. (\%) & mIoU \\
\midrule
{$[3,3,3];[3];[3,3]$} & 0.8 & 51 &  76.9 & 38.0 \\
{$[5,5,5];[5];[5,5]$} & 0.8 & 52 & 77.0 & 38.1 \\
\rowcolor{OverLoCKRow}{$[7,7,7];[7];[7,7]$} (ours) & 0.8 & 53 & \textbf{77.3} & \textbf{38.8} \\
{$[9,9,9];[9];[9,9]$} & 0.8 & 55 & 77.1 & 38.3 \\
{$[5,5,5];[7];[7,7]$} & 0.8 & 52 & 77.0 & 38.5 \\
{$[7,7,7];[5];[5,5]$} & 0.8 & 52 & 77.2 & 38.5 \\
\bottomrule\end{tabular}}
\captionof{table}{RepDWConv kernel sizes for Base, Overview, and Focus stages.}\label{tab:v2-kernel}
\end{minipage}\par

\paragraph{Overview-Net depth.}
Table~\ref{tab:v2-depth} varies how much processing the overview receives before it guides the
Focus-Net. With zero blocks, the downsampled Base-Net output directly supplies the initial
overview. This retains the guidance path and tests it with no Overview-Net mixer. It gives
76.9\% top-1 accuracy and 37.7\% mIoU at 53 ms.

The default one-block variant applies the Overview-Net mixer once before guidance. It reaches
77.3\% and 38.8\% at 53 ms, an improvement of 0.4\% and 1.1\%. Both latencies round to 53 ms. The two-block variant processes the overview through one further block. It increases
the budget from 0.8 to 0.9 GFLOPs and the latency to 55 ms, while yielding 76.6\% and 38.3\%.
One block gives the strongest scores among the tested depths.
\par
\noindent\begin{minipage}{\columnwidth}
\centering
{\small\setlength{\tabcolsep}{2pt}
\begin{tabular}{@{}lcccc@{}}\toprule
Overview blocks & \# F & Lat. & Acc. & mIoU \\
\midrule
0 & 0.8 & 53 & 76.9 & 37.7 \\
\rowcolor{OverLoCKRow}1 (ours) & 0.8 & 53 & \textbf{77.3} & \textbf{38.8} \\
2 & 0.9 & 55 & 76.6 & 38.3 \\
\bottomrule\end{tabular}}
\captionof{table}{Number of Overview-Net blocks.}\label{tab:v2-depth}
\end{minipage}\par

\paragraph{Mixer allocation in the Overview-Net.}
Table~\ref{tab:ablation_overview_allocation} reports two channel-allocation experiments. In
Overview-Net, MKA:Conv $2{:}1$ gives twice as many channels to MKA as to
RepDWConv, giving 38.5\% mIoU at 56 ms. MKA:Conv $1{:}2$ gives twice
as many channels to convolution and gives 38.7\% at 52 ms. The default MKA:Conv $1{:}1$
divides the channels evenly and achieves 38.8\% at 53 ms.

In the first Focus-Net stage, OFJA:Conv $1{:}1$ allocates equal widths to joint attention and
convolution, giving 38.4\% mIoU at 50 ms. The selected OFJA:Conv $2{:}1$ allocates twice as
many channels to OFJA and reaches 38.8\% at 53 ms. OFJA:Conv $3{:}1$ shifts more channels to
OFJA, yielding 38.5\% at 59 ms. The preferred split differs between constructing the overview
and exchanging information with the focus stream.
\par\noindent\begin{minipage}{\columnwidth}
\centering
\begin{minipage}[t]{\linewidth}
\centering
{
\small\normalfont
\setlength{\tabcolsep}{5.7pt}
\begin{tabular}{@{}lcccc@{}}
\toprule
Mixer allocation & \# F (G) & Lat. (ms) & Acc. (\%) & mIoU \\
\midrule
MKA:Conv $2{:}1$ & 0.8 & 56 & 76.9 & 38.5 \\
\rowcolor{OverLoCKRow}MKA:Conv $1{:}1$ (ours) & 0.8 & 53 & \textbf{77.3} & \textbf{38.8} \\
MKA:Conv $1{:}2$ & 0.8 & 52 & 77.0 & 38.7 \\
\midrule
OFJA:Conv $1{:}1$ & 0.8 & 50 & 77.0 & 38.4 \\
\rowcolor{OverLoCKRow}OFJA:Conv $2{:}1$ (ours) & 0.8 & 53 & \textbf{77.3} & \textbf{38.8} \\
OFJA:Conv $3{:}1$ & 0.8 & 59 & 77.1 & 38.5 \\
\bottomrule
\end{tabular}
}
\end{minipage}

\captionof{table}{Ablation of mixer channel ratios. The OFJA-to-convolution ratio is specified at the first Focus-Net stage.}
\label{tab:ablation_overview_allocation}
\end{minipage}\par

\paragraph{Block allocation between Focus-Net stages.}
Table~\ref{tab:ablation_focus_depth_allocation} redistributes eight blocks between the
$14\times14$ and $7\times7$ Focus-Net stages. The $1{:}3$ ratio places two blocks in the first
stage and six in the second, giving 76.7\% top-1 accuracy and 38.6\% mIoU at 61 ms. The
$3{:}1$ ratio places six blocks in the first stage and two in the second, giving 76.3\% and
38.2\% at 50 ms. The default $1{:}1$ ratio gives four blocks to each stage and reaches 77.3\%
and 38.8\% at 53 ms. The balanced allocation gives the best scores and intermediate latency
among the three settings.
\par\noindent\begin{minipage}{\columnwidth}
\centering
\begin{minipage}[t]{\linewidth}
\centering
{
\small\normalfont
\setlength{\tabcolsep}{1.7pt}
\renewcommand{\arraystretch}{1.04}
\begin{tabular}{@{}lcccccc@{}}
\toprule
Ratio & Focus-1 & Focus-2 & \# F (G) & Lat. (ms) & Acc. (\%) & mIoU \\
\midrule
$1{:}3$ & 2 & 6 & 0.8 & 61 & 76.7 & 38.6 \\
\rowcolor{OverLoCKRow}$1{:}1$ (ours) & 4 & 4 & 0.8 & 53 & \textbf{77.3} & \textbf{38.8} \\
$3{:}1$ & 6 & 2 & 0.8 & 50 & 76.3 & 38.2 \\
\bottomrule
\end{tabular}
}
\end{minipage}

\captionof{table}{Ablation of depth allocation between the two Focus-Net stages.
Focus-1 and Focus-2 denote the stages operating at $14\times14$ and
$7\times7$ resolution, respectively.}
\label{tab:ablation_focus_depth_allocation}
\end{minipage}\par

\paragraph{Placement of auxiliary supervision.}
During ImageNet-1K pretraining, we optimize the main classification head
together with a lightweight auxiliary classification head. Using the notation
of the main paper, the main head predicts from the final focus feature $F^L$.
For an input--label pair $(x,y)$, the classification objective is
\begin{equation}
\mathcal{L}_{\mathrm{cls}} =
\mathrm{CE}\!\left(H_{\mathrm{task}}(F^L),y\right)
+ \lambda_{\mathrm{aux}}\,
\mathrm{CE}\!\left(H_{\mathrm{aux}}(\widetilde{O}),y\right),
\end{equation}
where $\widetilde{O}$ denotes the context feature selected for auxiliary
supervision. The auxiliary head provides an additional gradient path during
training and is removed at inference; the inference prediction therefore
remains $\hat{y}=H_{\mathrm{task}}(F^L)$.

The ablation compares training without an auxiliary head, supervision of the initial overview $O^0$, and supervision of the final overview $O^L$. The main classifier always uses $F^L$. The final overview has received detailed focus evidence through OFJA, so its auxiliary loss supervises the coupled pathway.

In Table~\ref{tab:ablation_aux_placement}, None gives 76.8\% top-1 accuracy and 37.4\% mIoU.
Supervision at the Overview-Net output gives 76.9\% and 37.8\%. Post-Focus supervision gives
77.3\% and 38.8\%. All three settings have the same recorded inference latency of 53 ms.

\par\noindent\begin{minipage}{\columnwidth}
\centering
\begin{minipage}[t]{\linewidth}
\centering
{
\small\normalfont
\setlength{\tabcolsep}{3pt}
\begin{tabular}{@{}llcccc@{}}
\toprule
Aux. target & \# F (G) & Lat. (ms) & Acc. (\%) & mIoU \\
\midrule
None  & 0.8 & 53 & 76.8 & 37.4 \\
Overview-Net output  & 0.8 & 53 & 76.9 & 37.8 \\
\rowcolor{OverLoCKRow}Post-Focus context (ours)  & 0.8 & 53 & \textbf{77.3} & \textbf{38.8} \\
\bottomrule
\end{tabular}
}
\end{minipage}

\captionof{table}{Ablation of auxiliary supervision placement. The auxiliary head is used only during pretraining.}
\label{tab:ablation_aux_placement}
\end{minipage}\par

\subsection{Accuracy--Efficiency Comparisons on Dense Prediction Tasks}
\label{sec:cross_task_efficiency}

\begin{figure*}[t]
\centering
\includegraphics[width=0.85\textwidth]{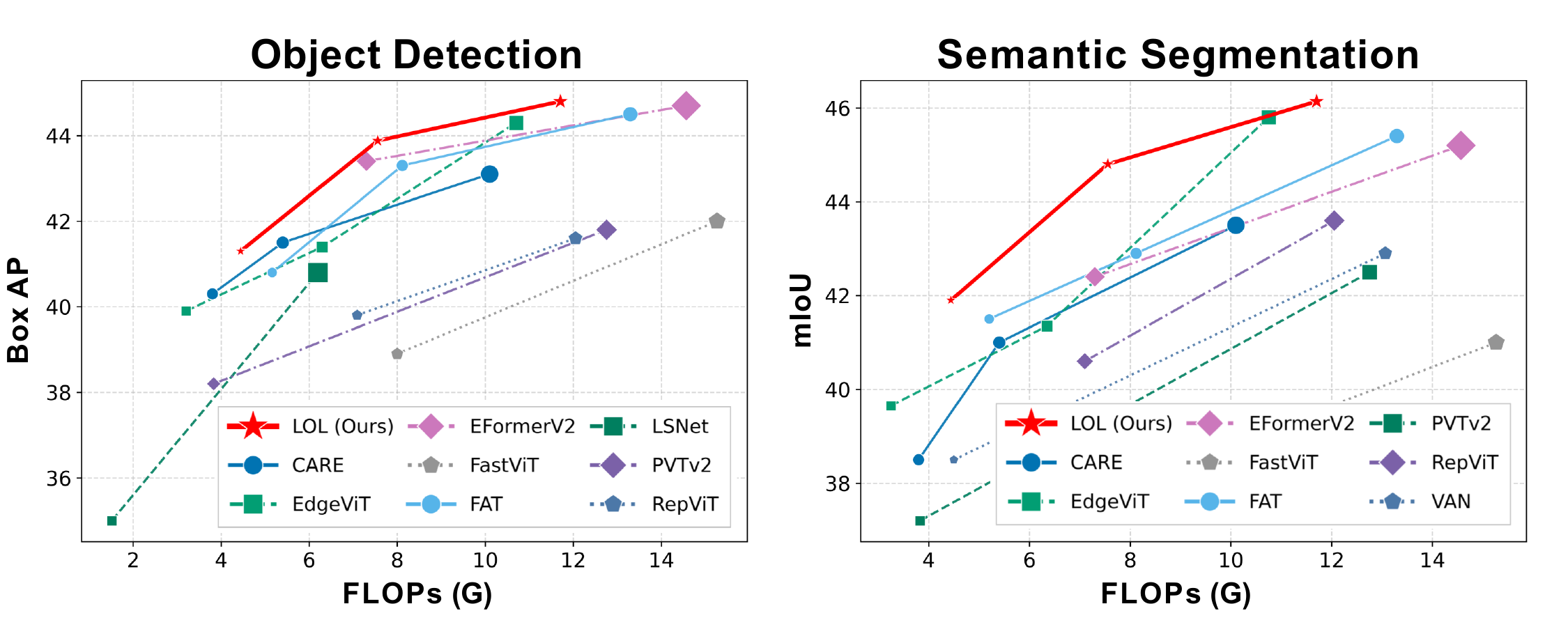}
\caption{Accuracy--efficiency comparisons on dense prediction tasks. The left
panel compares COCO box AP against FLOPs for object detection with Mask R-CNN,
and the right panel compares ADE20K mIoU against FLOPs for semantic
segmentation with Semantic FPN. In both panels, the \modelname{} family forms a favorable performance frontier.
The size of data points is proportional to parameter count.}
\label{fig:cross_task_lineplots}
\end{figure*}

Figure~\ref{fig:cross_task_lineplots} summarizes the accuracy--efficiency
trade-off on the two dense prediction tasks in the main paper: COCO object detection and ADE20K
semantic segmentation. The two panels report box AP and mIoU, respectively,
against FLOPs. These tasks test complementary aspects of transfer:
COCO requires instance-level localization, whereas ADE20K requires dense
pixel-level recognition over the entire scene. Across both settings, the
\modelname{} variants lie on a favorable performance frontier and achieve
higher AP or mIoU than representative lightweight backbones at comparable
computational budgets. The consistent trend across detection and segmentation
shows that the accuracy gains transfer beyond image classification while keeping the computational efficiency.

\subsection{Implementation Details}
\label{sec:implementation_architecture}

\label{sec:supp_implementation}

\paragraph{Image classification.}
We train all \modelname{} variants from scratch on
ImageNet-1K for 300 epochs using PyTorch and
\texttt{timm}, with an input resolution of $224\times224$. We use AdamW with an
initial learning rate of $6\times10^{-3}$ and cosine decay. Training is
distributed over eight Nvidia H800 GPUs with 256 images per GPU, yielding a
total batch size of 2048. The data pipeline uses random resized cropping and
horizontal flipping, together with RandAugment~\cite{cubuk2019randaugmentpracticalautomateddata}, Mixup~\cite{zhang2018mixupempiricalriskminimization}, CutMix~\cite{yun2019cutmixregularizationstrategytrain}, random erasing~\cite{zhong2017randomerasingdataaugmentation}, color jitter~\cite{zini2023planckianjittercounteringcolorcrippling}, and label smoothing~\cite{Zhang_2021}. We additionally apply weight decay of $0.05$ and stochastic depth with a rate of $0.1$. During pretraining, we use the auxiliary classification loss
on the context feature with $\lambda_{\mathrm{aux}} = 0.4$. The auxiliary head is removed at inference.

\paragraph{Object detection and instance segmentation.}
We initialize each backbone with its ImageNet-1K-pretrained weights and train
Mask R-CNN on COCO 2017 using
MMDetection. Following the convention, all models are optimized with AdamW for 12 epochs using an initial
learning rate of $2\times10^{-4}$ and a total batch size of 16. Training images are resized to an input resolution of
$1333\times800$. We evaluate on the 5K-image COCO validation split and
report the standard box AP and mask AP metrics.

\paragraph{Semantic segmentation.}
We train semantic segmentation on ADE20K. Each
ImageNet-1K-pretrained backbone is paired with a Semantic FPN
decoder in MMSegmentation. We use AdamW with an
initial learning rate of $2\times10^{-4}$, polynomial learning-rate decay, and
a total batch size of 32. Following the common 40K-iteration
protocol, all
models are trained at $512\times512$ resolution. We report single-scale mIoU
over the 150 ADE20K semantic categories.

\subsection{Qualitative Analyses}
\label{sec:qualitative_analyses}

\subsubsection{Overview-Guided Context Interaction}
\label{sec:qualitative_context}

\begin{figure*}[t]
\centering
\includegraphics[width=\textwidth]{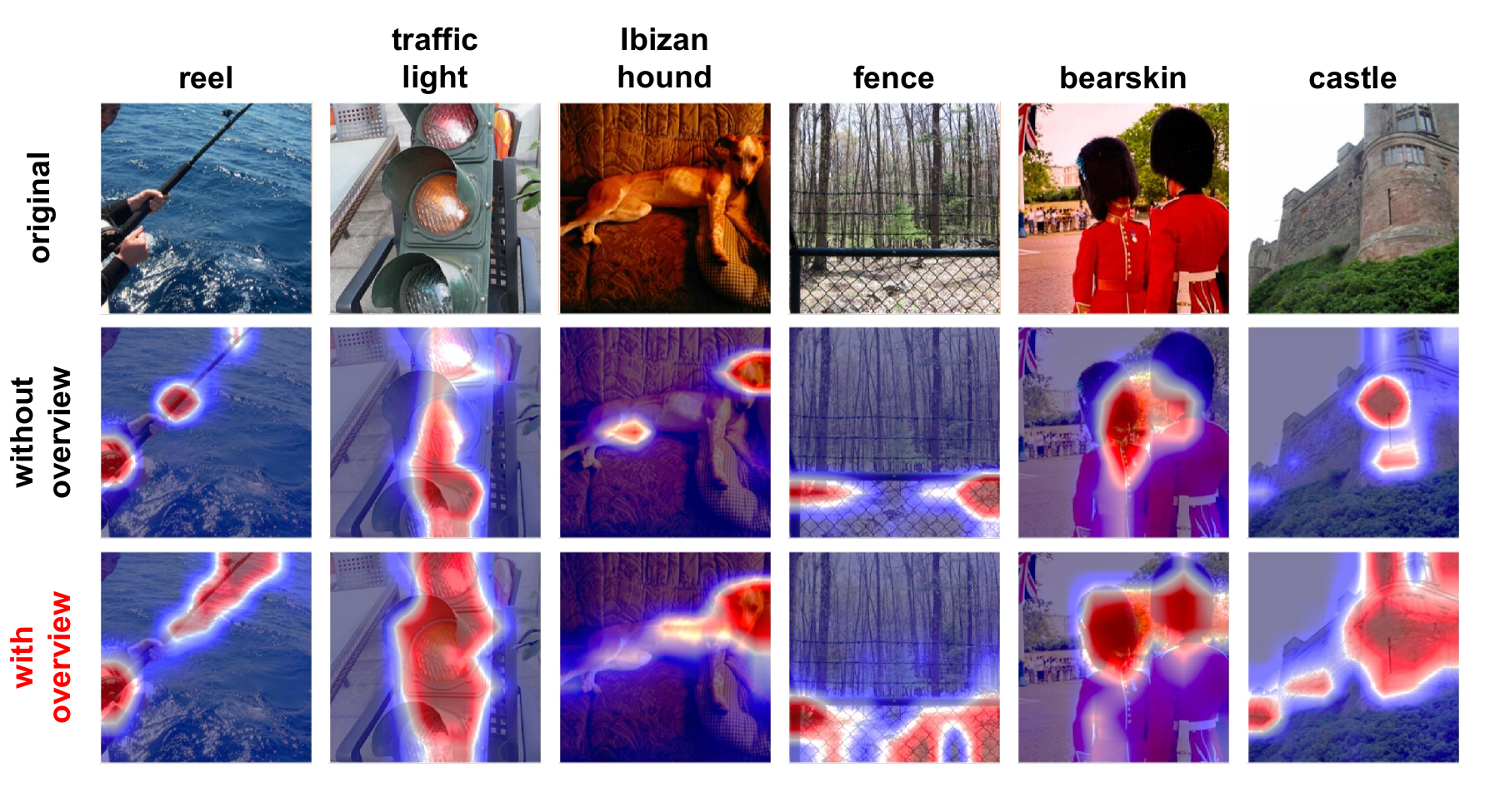}
\caption{
Effect of overview guidance on class-specific Grad-CAM responses.
Columns show six ImageNet-1K validation examples; rows show the original input image, the response without overview guidance, and the response of the complete \modelname-T, respectively. 
For the ``without overview'' response, the overview context maps in the Focus-Net stages are masked with zeros, while all weights and remaining operations are unchanged, so that the model cannot receive the guidance from the contextual overview. 
Red indicates a stronger response. With overview guidance, the responses generally extend across broader and more continuous class-relevant structures, suggesting that the Focus-Net features are effectively guided by the contextual overview evidence.
}

\label{fig:qualitative_context}
\end{figure*}

To further evaluate the effect of overview-guided context integration, we compare the class activation maps of \modelname{}-T with and without contextual overview guidance. For the without-overview condition, the overview feature maps supplied to the Focus-Net are replaced with zero-value masks at each Focus-Net stage, while all model parameters and remaining operations are kept unchanged. This prevents the Focus-Net from receiving contextual guidance from the Overview-Net.

As shown in Figure~\ref{fig:qualitative_context}, without overview guidance, the responses tend to concentrate on isolated discriminative parts or nearby high-contrast regions. The traffic-light response is separated across individual lamps, the hound response covers only small portions of the head and body, the bearskin response wrongly focuses on the soldiers' faces, and the responses for the reel and castle classes are confined to localized regions. With overview guidance, the activation maps generally cover more continuous class-relevant structures: the traffic-light assembly is connected vertically, the hound response extends across both its head and torso, the bearskin response correctly focuses on the bearskin objects, and subtantially broader portions of the reel and castle are represented. For thin or repetitive structures such as the reel and fence, the response also extends across a subtantially wider span of related visual evidence rather than relying primarily on point-like cues.

These visualizations suggest that overview guidance helps the Focus-Net associate spatially separated but semantically related cues, reducing its reliance on the strongest local textures alone. The resulting broader and more object-aligned responses are consistent with the intended improvement in representation capacity: under lightweight computational budget, the model can better retain object-level organization while resolving detailed appearance, therefore providing support for the proposed overview--focus information flow.

\subsubsection{Downstream Predictions}
\label{sec:qualitative_downstream}

\begin{figure*}[t]
\centering
\includegraphics[width=\textwidth]{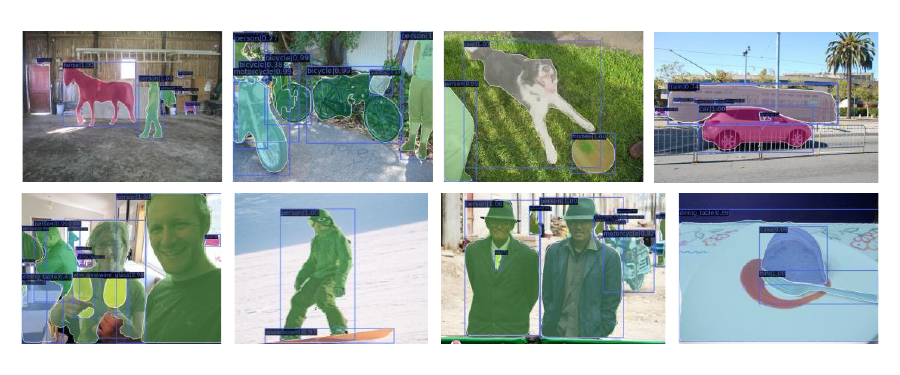}
\caption{Qualitative COCO object-detection and instance-segmentation
predictions. Each panel overlays the predicted bounding boxes, category
labels, confidence scores, and instance masks. The examples cover isolated
and overlapping instances, cluttered scenes, and substantial changes in
object scale.}
\label{fig:qualitative_detection}
\end{figure*}

\begin{figure*}[t]
\centering
\includegraphics[width=\textwidth]{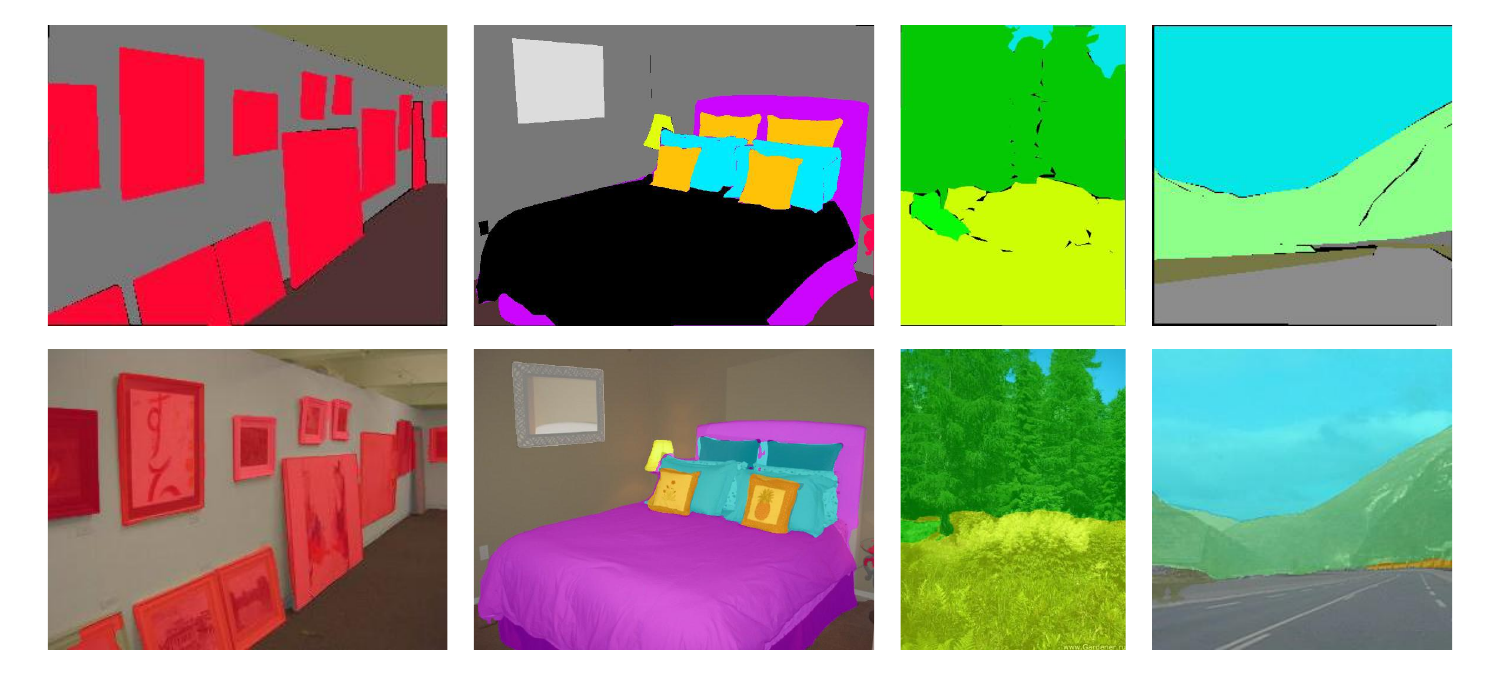}
\caption{Qualitative ADE20K semantic-segmentation predictions. Each column
shows one scene, with the ground truth semantic label mask in the top row and
the predicted segmentation result on the input image in the bottom row.}
\label{fig:qualitative_segmentation}
\end{figure*}

Figures~\ref{fig:qualitative_detection} and
\ref{fig:qualitative_segmentation} visualize downstream predictions obtained
after transferring the ImageNet-1K-pretrained \modelname-T backbone to COCO
object detection and instance segmentation and to ADE20K semantic
segmentation, respectively.

\paragraph{Object detection and instance segmentation.}
Figure~\ref{fig:qualitative_detection} illustrates the object detection and instance segmentation results obtained by the \modelname-T model. It shows that the detector can identify
large foreground objects while retaining smaller secondary instances in the
same scene. In scenes containing nearby people, bicycles, or motorcycles, the
predicted boxes and masks remain associated with individual objects despite
substantial overlap and background clutter. The predictions also follow the
visible extent of objects with varied shapes and scales, from large animals and
vehicles to compact objects. These examples indicate that the transferred
representation provides both the semantic cues needed for recognition and the
spatial detail required for instance-level localization.

\paragraph{Semantic segmentation.}
Figure~\ref{fig:qualitative_segmentation} illustrates the semantic segmentation results obtained by the \modelname-T model in both indoor and outdoor scenes. In the indoor examples, the predictions
separate adjacent objects and surfaces, including frames, furniture, bedding,
and surrounding walls. In the outdoor examples, they preserve coherent
predictions over broad regions such as sky, vegetation, terrain, and road while
following their extended interfaces. Together with the instance-level results,
these visualizations suggest that the increased representation capacity of
\modelname{} transfers to both object-centric reasoning and dense spatial
understanding.

\clearpage

\end{document}